\documentclass{article}
\usepackage{arxiv}
\usepackage[utf8]{inputenc}
\usepackage[T1]{fontenc}
\usepackage{amsmath,amssymb}
\usepackage{booktabs}
\usepackage{multirow}
\usepackage{graphicx}
\usepackage{xcolor}
\usepackage{array}
\usepackage{tabularx}
\usepackage{threeparttable}
\usepackage{adjustbox}
\usepackage[hyphens]{url}
\usepackage{microtype}
\usepackage[font=small,labelfont=bf]{caption}
\usepackage{placeins}  
\usepackage{tikz}
\usepackage{listings}
\usepackage{iftex}
\iftutex\begingroup\catcode`\≤=\active \gdef≤{\ensuremath{\leq}}\endgroup\fi
\usetikzlibrary{arrows.meta,positioning,fit,calc}
\graphicspath{{figures/}}
\usepackage[numbers,sort&compress]{natbib}
\usepackage{authblk}
\usepackage{hyperref}
\hypersetup{colorlinks=true,linkcolor=blue!50!black,citecolor=blue!50!black,urlcolor=blue!50!black}

\newcommand{\pending}[1]{\textcolor{red}{[pending\if\relax\detokenize{#1}\relax\else: #1\fi]}}
\newcommand{\confirm}[1]{\textcolor{orange}{[confirm\if\relax\detokenize{#1}\relax\else: #1\fi]}}

\newcommand{\ci}[2]{\,{\scriptsize[#1, #2]}}

\newcommand{\backsection}[1]{\subsection*{#1}}

\title{Frontier vision-language models match specialised models on chest X-rays and locate findings better}
\renewcommand{\shorttitle}{Frontier VLMs on chest X-rays}

\author[1,*]{Yijun Zhou}
\author[3]{Torsten Hoefler}
\author[1,2,*]{Benedikt Helgason}
\affil[1]{Future Health Technologies, Singapore-ETH Centre, Campus for Research Excellence And Technological Enterprise (CREATE), Singapore}
\affil[2]{Institute for Biomechanics, ETH Zurich, Zurich, Switzerland}
\affil[3]{Department of Computer Science, ETH Zurich, Zurich, Switzerland}
\affil[*]{Corresponding authors: \texttt{yijun.zhou@sec.ethz.ch}, \texttt{bhelgason@ethz.ch}}
\date{}

\begin{document}
\maketitle

\begin{abstract}
Frontier vision-language models (VLMs), such as GPT, Claude, and Gemini, now succeed in many fields, from mathematics and coding to science. They also process photographs, documents, and charts, reason about them, and write detailed reports. In contrast, artificial intelligence for analysing chest radiographs usually relies on specialised models, namely medical VLMs trained specifically on medical data and classifiers trained on labelled radiographs. Yet the latest frontier VLMs have not been compared with these specialised models on the same images, for detecting a finding as well as locating it. We therefore compare Claude Fable 5.2, GPT-6.2 Astra, and Gemini 4 Neon with 15 open medical VLMs, 16 open general VLMs, and two classifiers on 1{,}000 public chest radiographs. A short prompt asks for two probabilities, one for lung opacity consistent with pneumonia and one for pneumothorax. A long prompt with boxes also asks the model to locate findings. We compare the predicted boxes with expert annotations. In accuracy, Astra ranks first on three of the four classification tasks, with an AUROC of 0.866 on lung opacity, against 0.857 for the best open medical VLM and at most 0.742 for the classifiers. In localisation, all three frontier VLMs place boxes with a higher mean overlap on lung opacity than every open VLM we could score. Furthermore, their AUROCs change by at most 0.024 under the long prompt, whereas those of the open medical VLMs fall by a median of 0.064. Taken together, these results show that frontier VLMs can match or beat models trained specifically for medicine, not only in accuracy, but also in localisation and in robustness to the prompt. However, the best open VLM on lung opacity has only 4.3 billion parameters, so a hospital can run it on its own graphics card and keep the images on site.

\end{abstract}


\section{Introduction}
Vision-language models (VLMs) such as GPT, Claude, and Gemini can now describe a photograph, read a chart, and answer questions about both. They are built to solve diverse tasks. We call the flagship general-purpose VLMs of the leading developers, available through hosted services without publicly released weights, \emph{frontier VLMs}. In contrast, analysing medical images still relies mostly on specialised models. Classifiers, such as DenseNet-121, learn from labelled radiographs to recognise particular findings~\cite{cohen2022torchxrayvision,huang2017densely}. More recently, researchers have trained VLMs specifically on medical data. Models such as MedGemma~\cite{sellergren2026medgemma} and Lingshu~\cite{xu2025lingshu} can answer questions about a radiograph in their own words.

Earlier studies have tested only parts of this comparison. When asked for a `yes' or `no' answer, general-purpose VLMs missed most cases of pneumothorax (air around the lung)~\cite{guzel2026pneumothorax}. In another study, a network trained on paediatric radiographs outperformed the three general-purpose VLMs it was compared with at detecting pneumonia in children~\cite{haupt2026pediatric}. In contrast, GPT-5.4 ranked images well for three other findings when its reported confidence was used as a score~\cite{haupt2026benchmarking}. For localisation, a further study gave the models the diagnosis and asked them only to locate the finding~\cite{gosai2025beyond}. However, the frontier VLMs available in December 2026 have not been compared with medical VLMs and trained classifiers on the same images, for detecting a finding as well as locating it.

We therefore compare three groups of VLMs on 1{,}000 public chest radiographs: three frontier VLMs (Claude Fable 5.2, GPT-6.2 Astra, and Gemini 4 Neon), 16 open general VLMs, and 15 open medical VLMs. The two open groups have publicly available weights with 3.1 billion to 2.8 trillion parameters, and they differ in whether they are specialised for medicine. We also evaluate two trained classifiers. The images come from ChestX-ray14 of the National Institutes of Health (NIH) with expert labels, the Pneumonia Detection Challenge of the Radiological Society of North America (RSNA), PTX-498, and the paediatric pneumonia set of Kermany et al.~\cite{wang2017chestxray8,majkowska2020chest,shih2019augmenting,wang2021ptx498,kermany2018identifying}. A short prompt asks for the probability of lung opacity consistent with pneumonia and for the probability of pneumothorax. From these probabilities, we compute the area under the receiver operating characteristic curve (AUROC), which measures how well a model ranks images with a finding above images without it. A long prompt with boxes asks for a probability and boxes for each of 14 named findings, without providing the diagnosis. Both prompts were fixed before any model was tested on these images, and unreadable answers count as errors.

Our contribution is a comparison of frontier VLMs with open medical VLMs, open general VLMs, and trained classifiers on the same chest radiographs. It covers three aspects, namely accuracy, localisation, and robustness to the prompt. In accuracy, GPT-6.2 Astra has the highest AUROC on three of four tasks, while an open medical VLM leads on the fourth. In localisation, all three frontier VLMs reach a higher mean box overlap on lung opacity than every open VLM we could score. Furthermore, their AUROCs hardly change under the long prompt, whereas those of both open groups fall significantly.

\section{Related work}

\paragraph{Classifiers and medical VLMs.} Early deep learning models for chest radiographs were mostly classifiers, which learn a fixed set of findings from labelled images~\cite{wang2017chestxray8,majkowska2020chest}. TorchXRayVision later collected such classifiers, trained on several public datasets, in one library~\cite{cohen2022torchxrayvision}. Beyond classifiers, medical VLMs such as CheXagent~\cite{chen2024chexagent}, Lingshu~\cite{xu2025lingshu}, and MedGemma~\cite{sellergren2026medgemma,sellergren2026medgemma15} can also answer questions and write reports. Many of them start from a general base model, such as Gemma 3~\cite{gemma2025gemma3} for MedGemma 1 and 1.5. Both classifiers and medical VLMs are trained specifically on labelled medical images or on pairs of medical images and text.

\paragraph{Frontier VLMs.} Early tests of general-purpose VLMs on chest radiographs gave mixed results~\cite{guzel2026pneumothorax,haupt2026pediatric,haupt2026benchmarking}. More recently, the RadRead benchmark tested models including GPT-6 Astra and Claude Fable 5.1 on radiographs chosen to be difficult for these models. Averaged over five attempts per case, the best model solved 25.9\% of the cases~\cite{radread2026}. However, none of these studies compared their general-purpose VLMs with medical VLMs.

\paragraph{Comparisons between general-purpose and medical VLMs.} Jeong et al.\ found that medical VLMs did not have a consistent advantage over their general-purpose base models, once each model had its own best prompt~\cite{jeong2024medical}. In contrast, MedGemma ranked chest radiographs better than Gemma 3, its general base model~\cite{wienholt2026single}. The MedGemma reports also compared it with Gemini on chest radiographs labelled by experts~\cite{sellergren2026medgemma,sellergren2026medgemma15}. For localisation, GPT-5 found the correct region more often than MedGemma when both were given the diagnosis~\cite{gosai2025beyond}. Similarly, GPT-5.5 drew better boxes than two medical VLMs on mixed radiology images~\cite{chen2026grounding}. Sage-Med compared frontier, open general, and medical VLMs on chest radiograph questions and on boxes around pneumonia in a separate set of radiographs. Its own medical VLM matched the frontier VLM GPT-6.2 Sol on the box task~\cite{sagemed2026}. However, these studies measured detection and localisation on different images, or gave the model the diagnosis before it drew boxes. Thus, they cannot show whether a VLM that detects a finding well also finds where it is, and whether it keeps its accuracy under another prompt.

\section{Experimental setup}\label{sec:methods}

\begin{figure}[!htb]
\centering
\includegraphics[width=\linewidth]{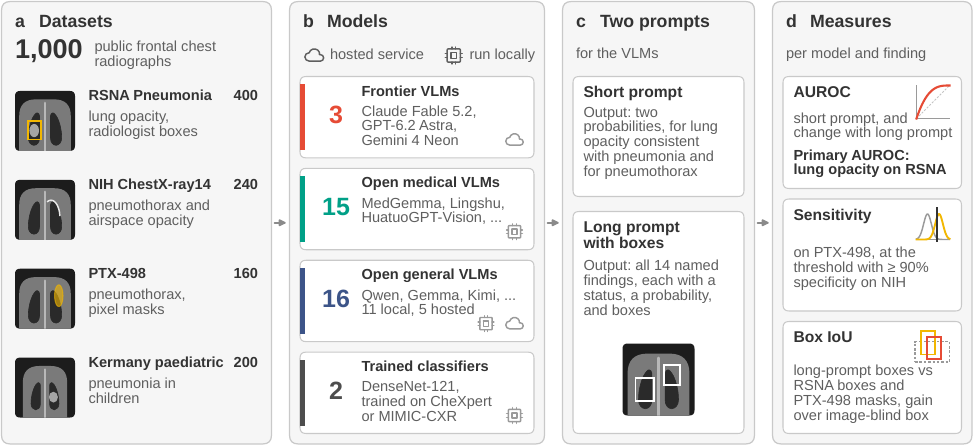}
\caption{Study design. (a) The main analysis uses 1{,}000 public frontal chest radiographs. (b) The numbers show how many models we tested in each group. The classifier group includes two versions of DenseNet-121. (c) Each VLM that answers our prompts receives the image, followed by one of two prompts. The short prompt requests two probabilities. For each of 14 findings, the long prompt with boxes requests a status, a probability where assessment is possible, and boxes where the finding can be located. Appendix~\ref{app:prompts} gives both prompts verbatim. (d) The primary measure is the AUROC for lung opacity on RSNA under the short prompt. For PTX-498 sensitivity, we use the threshold that correctly excludes pneumothorax in at least 90\% of NIH images without it. For localisation, we measure how much better the model's boxes overlap the expert annotations (intersection over union, IoU) than a fixed box placed without seeing the image.}
\label{fig:design}
\end{figure}

Figure~\ref{fig:design} summarises the study design. All VLMs that answer our prompts receive the same wording, and each measure uses the same scoring rules for all models. We developed the evaluation on separate images and fixed both prompts before testing. All models are tested as released, without solved examples or further training, which is known as zero-shot evaluation.

\subsection{Datasets}
We randomly selected 1{,}000 frontal chest radiographs from four public datasets, which we call NIH, RSNA, PTX-498, and Kermany (Table~\ref{tab:data}). Kermany is the paediatric pneumonia set, named after the first author of its paper~\cite{kermany2018identifying}. Three of the four datasets provide our four classification tasks, namely lung opacity on RSNA, pneumothorax and airspace opacity on NIH, and pneumonia in children on Kermany. An opacity is an area of the lung that looks whiter than normal and can be a sign of pneumonia. Lung opacity and airspace opacity are the terms used in the RSNA and NIH labels, respectively. PTX-498 is a public set of radiographs from three other hospitals. All its images show pneumothorax, so we use it to test sensitivity and localisation. We took one image per patient wherever the dataset identifies patients. RSNA and NIH ChestX-ray14 share the same image archive, so we made sure that no patient appears in both samples. Appendix~\ref{app:selection} provides the details of the selection. All images keep the original 8-bit greyscale of the public release and measure 1{,}024\,$\times$\,1{,}024 pixels. Only the Kermany images had to be resized, and we kept their proportions by adding black padding. Every model receives the same image file, and each local model then applies its own default resizing and normalisation.

\begin{table}[!htb]
\centering
\caption{Datasets and number of images with and without each finding. The two NIH rows use the same 240 images, with labels that experts agreed on. The RSNA images without lung opacity are 100 normal images and 100 images with other abnormalities. The Kermany images without pneumonia are all normal.}
\label{tab:data}
\footnotesize
\begin{tabular}{@{}llrrl@{}}
\toprule
Dataset & Finding & With & Without & Expert marking \\
\midrule
NIH ChestX-ray14~\cite{wang2017chestxray8,majkowska2020chest} & Pneumothorax & 80 & 160 & -- \\
 & Airspace opacity & 124 & 116 & -- \\
RSNA Pneumonia Detection Challenge~\cite{shih2019augmenting} & Lung opacity & 200 & 200 & Boxes \\
PTX-498~\cite{wang2021ptx498} & Pneumothorax & 160 & 0 & Pixel masks \\
Kermany (children)~\cite{kermany2018identifying} & Pneumonia & 100 & 100 & -- \\
\bottomrule
\end{tabular}
\end{table}

\subsection{Models}
\paragraph{Frontier VLMs.} We test the flagship VLMs of Anthropic, OpenAI, and Google, namely Claude Fable 5.2~\cite{anthropic2026fable52}, GPT-6.2 Astra~\cite{openai2026gpt62}, and Gemini 4 Neon~\cite{gdm2026gemini4neon}. We call them Fable, Astra, and Gemini, respectively. The reasoning setting controls how much a model reasons before it answers. We use the highest setting of each model, which is \emph{max} for Fable and Astra and \emph{xhigh} for Gemini. Gemini 4 Neon ranked first at this setting among the Gemini 4 models on the Artificial Analysis Intelligence Index, a public ranking of language models~\cite{artificialanalysis2026index}. We access Fable and Astra through the vendor's application programming interface (API) or command-line interface (CLI). Through both access routes, we send the same image and prompt to the same model at the same reasoning setting (Appendix~\ref{app:runs}). We accessed Gemini through Google's Antigravity CLI.

\paragraph{Open medical and open general VLMs.} Open means that the model weights are published. We ran the 15 open medical VLMs (3.1 to 35.3 billion parameters) and 11 of the 16 open general VLMs (4.3 to 56.8 billion parameters) on our own graphics processing units (GPUs). To select the other five, we took the highest-ranked open models with image input on the Artificial Analysis Intelligence Index~\cite{artificialanalysis2026index}, one per developer. These five are Kimi K3.1 Pro, Hy4, Ling 3.2 Flash, DeepSeek V4.1 Flash, and Inkling 2 Small, with up to 2.8 trillion parameters (Table~\ref{tab:models}). We queried them through hosted services (Appendix~\ref{app:runs}). The open medical VLMs include the MedGemma~\cite{sellergren2026medgemma,sellergren2026medgemma15,mahvar2026medgemma2}, Lingshu~\cite{xu2025lingshu}, HuatuoGPT-Vision~\cite{huatuo2026vision2}, and Hulu-Med~\cite{jiang2025hulumed} families, and the open general VLMs include the Gemma~\cite{gemma2025gemma3,gemma2026gemma4} and Qwen~\cite{bai2025qwen25vl,bai2025qwen3vl,qwen2026qwen36,qwen2026qwen4} families. Table~\ref{tab:models} lists every model with its release date and, where published, its size and architecture. In model names, B stands for billion parameters, and Table~\ref{tab:models} explains A4B, A3B, and E4B. A VLM encodes information from image patches as visual tokens and generates its answer one text token at a time. A text token can represent a word, part of a word, or punctuation. At each step, the 26 open VLMs that we ran ourselves chose the most probable next token (greedy decoding), as in the evaluations of MedGemma~\cite{sellergren2025medgemmatr} and CheXagent~\cite{chen2024chexagent}. The frontier VLMs and the five hosted open VLMs used the default sampling of their providers. One open medical VLM, MAIRA-2~\cite{bannur2024maira2}, works differently. It follows its own reporting prompt, links findings to image regions, and gives no probabilities. We therefore apply a fixed rule to extract yes or no decisions and boxes from its reports (Appendix~\ref{app:runs}).

\paragraph{Trained classifiers.} Our reference classifier is the TorchXRayVision~\cite{cohen2022torchxrayvision} DenseNet-121~\cite{huang2017densely} trained on CheXpert~\cite{irvin2019chexpert}. We use its native input size of 224 pixels. We repeat every classifier comparison with a second DenseNet-121, which was trained on MIMIC-CXR~\cite{johnson2019mimic}. We call the two classifiers the CheXpert DenseNet and the MIMIC-CXR DenseNet. For both classifiers, we use the lung opacity score for RSNA and NIH airspace opacity. We use the pneumonia score for Kermany and the pneumothorax score for both pneumothorax datasets.

\subsection{Prompts}\label{sec:prompts}
We use a short prompt for classification and a long prompt with boxes for classification and localisation. The short prompt is our primary prompt. It asks for two probabilities, one for lung opacity consistent with pneumonia and one for pneumothorax. The long prompt asks about 14 findings. For each finding, it requests a status, a probability, and boxes drawn in a 1{,}024-pixel coordinate system (Appendix~\ref{app:prompts}). Because both prompts ask for probabilities, we can also measure how much a model's classification depends on the prompt. We report this as the AUROC under the long prompt minus the AUROC under the short prompt.

Every query starts a fresh session without tools such as web search. The model first receives one fixed system instruction with general rules for its answers (\emph{Complete the image evaluation exactly as requested. Use no tools.}), then the image, and then the prompt. CheXagent-2 3B receives only the short prompt, because the long prompt exceeds its length limit. The system instruction can also change how a model answers. For example, MedGemma 1.5 4B writes out its reasoning before some of its short-prompt answers, but only when it receives this instruction. We therefore repeat the short prompt without the instruction for all open VLMs except MAIRA-2.

We then turn each answer into one score per task, using the same rule to read all answers to our prompts. Both prompts ask directly for the probability of pneumothorax. For RSNA lung opacity, NIH airspace opacity, and Kermany pneumonia, we use the opacity probability from the short prompt. However, the long prompt has no single opacity question. For these three tasks, we therefore take the highest probability that the answer gives for pneumonia, consolidation, or infiltration, the findings that best match a lung opacity consistent with pneumonia.

Some model outputs are unreadable. For each task, we call an answer unreadable if it reaches its output limit or gives no probability between 0 and 1 for that task. We assign each unreadable answer the worst possible rank. For a positive image, we rank it below every readable answer, and for a negative image, above every readable answer. Coverage is the share of readable answers. We report a result only when coverage reaches 90\% on the images it is computed from, namely all images for the AUROC, the positive images for the IoU, and the NIH negatives and PTX-498 images separately for the sensitivity (Table~\ref{tab:cov}). Otherwise, the tables show the entry as unreadable. For example, CheXOne~\cite{chexone2026} and CheXagent-2 3B, two medical models for chest radiographs, gave too few readable answers for any AUROC.

\subsection{Evaluation metrics}
We evaluate classification, transfer to other hospitals, and localisation. For classification, we use the AUROC. With all answers readable, 0.5 corresponds to chance and 1 to a perfect ranking. Because unreadable answers get the worst rank, a model that ranks at random but has unreadable answers is expected to score below 0.5. Our primary measure is the AUROC for lung opacity on the 400 RSNA images under the short prompt. We estimate 95\% confidence intervals (CIs) with a bootstrap of 2{,}000 resamples. For the primary measure, we also test whether two models differ significantly, using the DeLong test~\cite{delong1988comparing} with Holm correction for multiple comparisons~\cite{holm1979simple}. We compare each frontier VLM with both classifiers and with a small and a large medical model, MedGemma 1.5 4B and MedGemma 27B. To test whether the long prompt changed the AUROCs of a group of models, we take each model's median change over its tasks and apply a two-sided Wilcoxon signed-rank test~\cite{wilcoxon1945individual}. For all other AUROC comparisons, we report the observed differences.

In practice, a model also needs a decision threshold that still works across hospitals. For pneumothorax, we set each model's threshold on NIH, so that it correctly calls at least 90\% of the images without pneumothorax negative (specificity). We then apply the same threshold to PTX-498 and report the sensitivity, which is the share of pneumothoraces that the model detects, overall and by pneumothorax size.

For localisation, we compare the boxes that a model draws under the long prompt with the radiologists' boxes on RSNA and the expert masks on PTX-498. We measure their intersection over union (IoU)~\cite{everingham2010pascal}, which is the shared area divided by the total area that either covers,
\begin{equation}
\mathrm{IoU} = \frac{|A \cap B|}{|A \cup B|}.
\end{equation}
Here, $A$ is the image region covered by the model's boxes, and $B$ is the region marked by the experts. The IoU ranges from 0, for no overlap, to 1, for a perfect match. A positive image without a box scores 0, and we average IoU over all positive images in each dataset. Because these findings often appear in similar places, a box can overlap with them by chance. For each dataset, we chose one fixed \emph{image-blind box} on separate images and used it on every test image in that dataset. The IoU gain is a model's mean IoU minus that of the image-blind box, and a model beats this box if the 95\% CI of its gain lies above zero. As a second control, we move each model's boxes to other images. If the boxes fit the image that the model sees, the overlap should fall. Appendix~\ref{app:numbers} gives further details of the evaluation.

\subsection{Repeatability and cost}
Our main results use one answer per model, image, and prompt. The frontier VLMs choose their words with some randomness, so the same query can give a different answer. To measure repeatability, we had them answer the short prompt twice on a fixed subset of 100 RSNA images. Each model used the same access route and settings both times. Spearman rank correlation~\cite{spearman1904proof} measures how closely each model's ordering of the images agrees between the two runs. To compare access routes, we repeated selected queries for Fable and Astra, switching between the API and the CLI (Appendix~\ref{app:runs}). We also report the median number of output tokens per image for all three models and for the five hosted open VLMs. For Fable and Astra, we estimate the cost per image from the input and output tokens, at the same token prices for both models. For the five hosted open VLMs, we report the charges of their hosts. The other 26 open VLMs ran on our own GPUs and thus have no per-image fee.

\subsection{Training data}
Some models may have seen our image sources during training. Tables~\ref{tab:exposure} and~\ref{tab:exposureadd} therefore show what is known about each model's use of each source. Several open medical VLMs list these sources in their training data. No full list of training data is published for the frontier VLMs, the open general VLMs, or Sage-Med-Preview.

\begin{table}[!htb]
\centering
\caption{Published information on which image sources the models used in training. SLAKE is a public dataset with ChestX-ray14 images, and COVID19-Radiography is one with RSNA and Kermany images. Held out means not used for training. Unknown means that no full list of training sets is published. Table~\ref{tab:exposureadd} gives the other open VLMs.}
\label{tab:exposure}
\footnotesize
\setlength{\tabcolsep}{4pt}
\begin{tabularx}{\linewidth}{>{\raggedright\arraybackslash}p{0.23\linewidth}>{\raggedright\arraybackslash}X>{\raggedright\arraybackslash}p{0.15\linewidth}>{\raggedright\arraybackslash}p{0.08\linewidth}>{\raggedright\arraybackslash}p{0.19\linewidth}}
\toprule
Model & ChestX-ray14 & RSNA & PTX-498 & Kermany \\
\midrule
MedGemma 1 4B, 1.5 4B, and 27B & at most 179 NIH images via SLAKE (the expert-labelled test set, which we use, is listed as held out) & not listed & not listed & not listed \\
\addlinespace
Lingshu 7B, 32B & yes & yes (via COVID19-Radiography) & not listed & part of the training split via COVID19-Radiography (we use the test split) \\
\addlinespace
Gemma 3, Qwen2.5-VL, Qwen3-VL, and frontier VLMs & unknown & unknown & unknown & unknown \\
\addlinespace
DenseNet-121 (CheXpert, MIMIC-CXR) & no & no & no & no \\
\bottomrule
\end{tabularx}

\end{table}

\FloatBarrier
\section{Results}\label{sec:results}

\subsection{Lung opacity on RSNA}
\begin{figure}[!htb]
\centering
\includegraphics{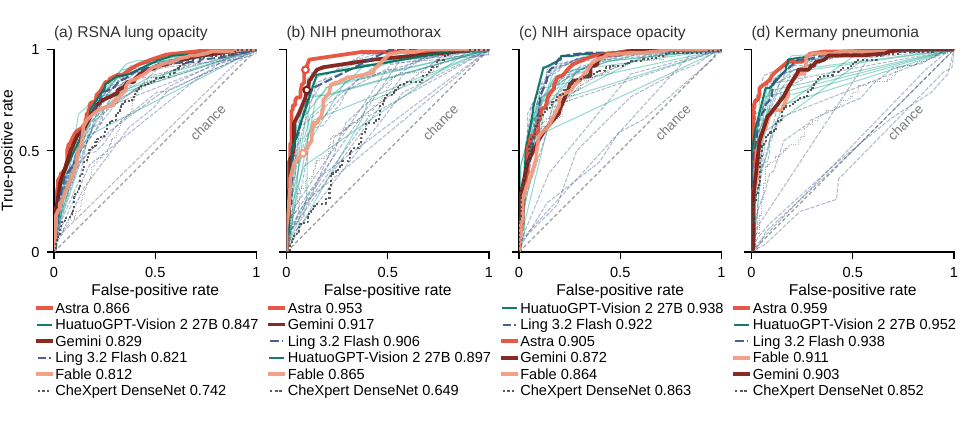}
\caption{Receiver operating characteristic (ROC) curves on the four tasks. The VLMs answered the short prompt. Thick solid red lines show frontier VLMs, and solid teal lines show open medical VLMs. Dashed navy lines show open general VLMs, and dotted grey lines show trained classifiers. The figure highlights all three frontier VLMs. For each other model type, it highlights the model with the highest mean AUROC across tasks. The legend gives each highlighted model's AUROC on the task shown. Pale lines show all other models. Tied probabilities produce straight segments in the curves. The dashed diagonal marks chance with all answers readable (AUROC 0.5). In (b), circles mark the operating point of each frontier VLM at the threshold for at least 90\% specificity on NIH, which we also use for PTX-498. In (d), Gemma 3 4B and Gemma 3 27B have AUROCs below 0.5 (0.437 and 0.492), and both 95\% confidence intervals include 0.5.}
\label{fig:roc}
\end{figure}

Astra had the highest AUROC for lung opacity on the 400 RSNA images (0.866, Table~\ref{tab:main} and Figure~\ref{fig:roc}a). MedGemma 1.5 4B had the highest AUROC among all open VLMs at 0.857, close to Astra. However, Gemini (0.829) and Fable (0.812) scored below MedGemma 1.5 4B. The best open general VLM, Qwen4 35B-A3B, reached 0.828. After Holm correction, none of the three frontier VLMs differed significantly from MedGemma 1.5 4B or MedGemma 27B (Appendix~\ref{app:numbers}).

In contrast, all three frontier VLMs ranked the RSNA images better than the trained classifiers. The CheXpert DenseNet reached an AUROC of 0.742 and the MIMIC-CXR DenseNet 0.713. Each frontier VLM had a significantly higher AUROC than either classifier after Holm correction (Appendix~\ref{app:numbers}). The hard part of this task was to tell opacity from other abnormalities. The three frontier VLMs and MedGemma 1.5 4B all distinguished images with opacity from normal images (AUROCs of 0.92 to 0.97) more reliably than from images with other abnormalities (0.70 to 0.76).

\begin{table}[!htb]
\centering
\caption{Main results. The first four score columns give AUROCs. The VLMs answered the short prompt. The Params column gives the total number of parameters in billions, and a dash means that the developer does not publish it. The last column gives PTX-498 sensitivity using each model's threshold for at least 90\% specificity among NIH images without pneumothorax. For each open VLM family with an AUROC, we show the model with the highest mean AUROC across the four tasks. We also show MedGemma 1.5 4B, the open VLM with the highest AUROC on RSNA. Table~\ref{tab:main_full} lists every model with an AUROC, including the second classifier. Years give the release of each model, or of the TorchXRayVision paper for the classifier. In each score column, bold marks the highest value shown and underlining marks the lowest. PTX, pneumothorax. $^{\dagger}$Of these, 20.5 billion are in lookup tables. $^{\ast}$The training data of these models include, or for Hulu-Med may include, large sets of ChestX-ray14, RSNA, or Kermany images (Tables~\ref{tab:exposure} and~\ref{tab:exposureadd}).}
\label{tab:main}
\footnotesize
\setlength{\tabcolsep}{3pt}
\begin{tabular}{@{}lrccccc@{}}
\toprule
 & & \multicolumn{4}{c}{AUROC} & Sensitivity \\
\cmidrule(lr){3-6}\cmidrule(lr){7-7}
Model & Params (B) & RSNA opacity & NIH PTX & NIH airspace & Kermany pneumonia & PTX-498 \\
\midrule
\multicolumn{7}{l}{\emph{Frontier VLMs}} \\
\quad Claude Fable 5.2 (2026) & -- & 0.812 & 0.865 & 0.864 & 0.911 & 0.54 \\
\quad GPT-6.2 Astra (2026) & -- & \textbf{0.866} & \textbf{0.953} & 0.905 & \textbf{0.959} & \textbf{0.86} \\
\quad Gemini 4 Neon (2026) & -- & 0.829 & 0.917 & 0.872 & 0.903 & 0.62 \\
\multicolumn{7}{l}{\emph{Open medical VLMs}} \\
\quad MedGemma 1.5 4B (2026) & 4.3 & 0.857 & 0.849 & 0.869 & 0.837 & 0.31 \\
\quad MedGemma 2 26B-A4B (2026) & 25.8 & 0.842 & 0.848 & 0.907 & 0.941 & 0.12 \\
\quad Lingshu 7B$^{\ast}$ (2025) & 8.3 & 0.787 & 0.889 & 0.862 & 0.870 & 0.14 \\
\quad HuatuoGPT-Vision 2 27B (2026) & 27.8 & 0.847 & 0.897 & \textbf{0.938} & 0.952 & 0.64 \\
\quad Hulu-Med 7B$^{\ast}$ (2025) & 8.0 & 0.833 & 0.849 & 0.893 & 0.942 & 0.67 \\
\quad Sage-Med-Preview (2026) & 35.3 & 0.724 & 0.797 & \underline{0.752} & 0.864 & 0.66 \\
\multicolumn{7}{l}{\emph{Open general VLMs}} \\
\quad Gemma 4 26B-A4B (2026) & 25.8 & 0.827 & 0.749 & 0.915 & 0.949 & 0.23 \\
\quad Qwen4 35B-A3B (2026) & 56.8$^{\dagger}$ & 0.828 & 0.923 & 0.916 & 0.919 & 0.46 \\
\quad InternVL3.5 38B (2025) & 38.4 & 0.821 & 0.856 & 0.888 & 0.889 & 0.06 \\
\quad Kimi K3.1 Pro (2026) & 2{,}800 & 0.806 & 0.912 & 0.928 & 0.894 & 0.53 \\
\quad Hy4 (2026) & 774 & \underline{0.708} & 0.727 & 0.848 & \underline{0.725} & 0.12 \\
\quad Ling 3.2 Flash (2026) & 560 & 0.821 & 0.906 & 0.922 & 0.938 & 0.66 \\
\quad DeepSeek V4.1 Flash (2026) & 763 & 0.827 & 0.827 & 0.905 & 0.923 & 0.40 \\
\quad Inkling 2 Small (2026) & 594 & 0.795 & 0.807 & 0.893 & 0.927 & 0.42 \\
\multicolumn{7}{l}{\emph{Trained classifier}} \\
\quad DenseNet-121 (CheXpert, 2022) & 0.007 & 0.742 & \underline{0.649} & 0.863 & 0.852 & \underline{0.01} \\
\bottomrule
\end{tabular}

\end{table}

\subsection{Pneumothorax, airspace opacity, and paediatric pneumonia}
Astra also had the highest AUROC for NIH pneumothorax and Kermany paediatric pneumonia. It therefore led on three of the four tasks (Table~\ref{tab:main} and Figure~\ref{fig:roc}). GPT-6.3 Astra, released after our main runs, had AUROCs within 0.02 of those of Astra on all four tasks under both prompts (Appendix~\ref{app:astra63}). NIH airspace opacity was the exception. There, ten open VLMs exceeded Astra's AUROC of 0.905, led by HuatuoGPT-Vision 2 27B at 0.938 (Table~\ref{tab:main_full}). DeepSeek V4.1 Flash narrowly exceeded Astra (0.9055 against 0.9045). By mean AUROC over the four tasks, HuatuoGPT-Vision 2 27B was the best open VLM, behind Astra and ahead of Gemini and Fable. Among the frontier VLMs, Gemini came second to Astra on every measure in Table~\ref{tab:main} except Kermany pneumonia, where Fable came second. All three frontier VLMs had higher AUROCs than both trained classifiers on every task, although Fable and the CheXpert DenseNet were nearly equal on NIH airspace opacity.

Astra also found the most pneumothoraces at the PTX-498 hospitals. With the thresholds set on NIH, its sensitivity under the short prompt was 0.86, compared with 0.62 for Gemini and 0.54 for Fable. The two Hulu-Med models had the highest sensitivity across the open medical and open general VLMs, at 0.67 each, above Gemini and Fable. Most other open VLMs and both classifiers detected fewer than a third of the cases (Table~\ref{tab:main_full}). On NIH, the same thresholds gave sensitivities of 0.90 for Astra and 0.49 for Fable, close to their PTX-498 values, whereas Gemini reached 0.80, well above its PTX-498 value. All three frontier VLMs found large pneumothoraces more often than small ones (Appendix~\ref{app:numbers}).

\subsection{Localisation}
\begin{figure}[!htb]
\centering
\includegraphics{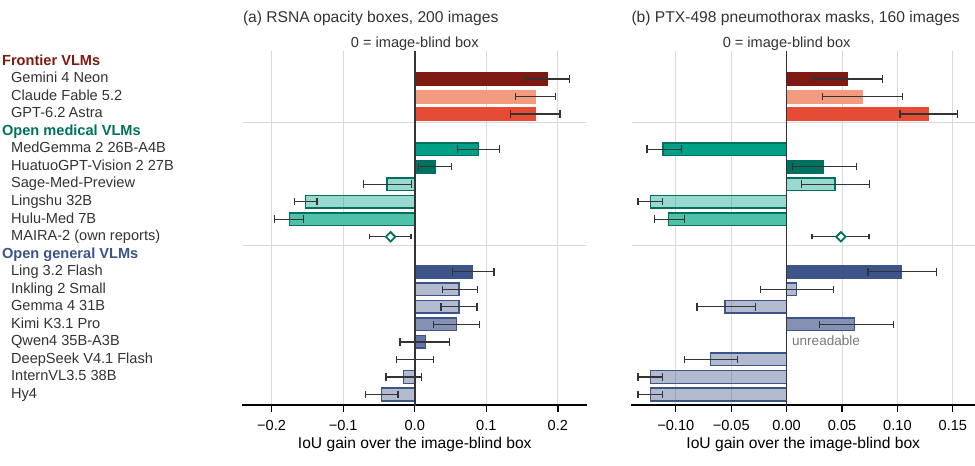}
\caption{Localisation gain over the image-blind box. Each bar shows a model's mean IoU minus that of the image-blind box, with its 95\% confidence interval. We chose one fixed box for RSNA and another for PTX-498 using separate images. Their mean IoUs on the test images were 0.207 and 0.123, respectively. Panel (a) uses RSNA opacity boxes, and panel (b), on a different scale, uses PTX-498 pneumothorax masks. For each open VLM family, the figure shows the model with the largest RSNA gain, and Figure~\ref{fig:loc_all} shows the three frontier VLMs and every open VLM with a localisation score. Within each type, models are sorted by their RSNA gain, and darker bars mark the open VLMs with the highest mean AUROC. The diamond at the end of the medical group marks MAIRA-2, whose boxes come from its own reports. A model that draws no box has an IoU of zero, so some bars in panel (b) end at the same value. A row marked unreadable means that too few answers were readable to calculate a score, as for Qwen4 35B-A3B in (b). Table~\ref{tab:loc} gives the values.}
\label{fig:loc}
\end{figure}

On RSNA, all three frontier VLMs had a higher mean IoU with the expert annotations than every open VLM with a localisation score (Figure~\ref{fig:loc} and Table~\ref{tab:loc}). On PTX-498, Ling 3.2 Flash had a higher mean IoU (0.226) than Fable (0.191) and Gemini (0.177), but a lower one than Astra (0.251). The frontier VLMs also beat the image-blind box on both datasets. Of the open VLMs, seven beat it on RSNA and five on PTX-498. A high AUROC did not imply good boxes. DeepSeek V4.1 Flash had a lung-opacity AUROC of 0.827, close to the best open general VLM, but its mean overlap matched that of the image-blind box on RSNA (0.208 against 0.207) and fell below it on PTX-498 (0.054 against 0.123). On RSNA, the image-blind box had a mean IoU of 0.207, compared with 0.375 to 0.392 for the three frontier VLMs and 0.296 for the next best model, MedGemma 2 26B-A4B. The frontier VLMs thus gained about twice as much over this box as MedGemma 2 26B-A4B. On PTX-498, Astra drew a box on 80\% of the images and gained the most. Fable and Gemini each drew one on 46\% of the images, and Ling 3.2 Flash gained more than both ($+0.103$ against $+0.068$ and $+0.054$).

\begin{figure}[!htb]
\centering
\includegraphics[width=\linewidth]{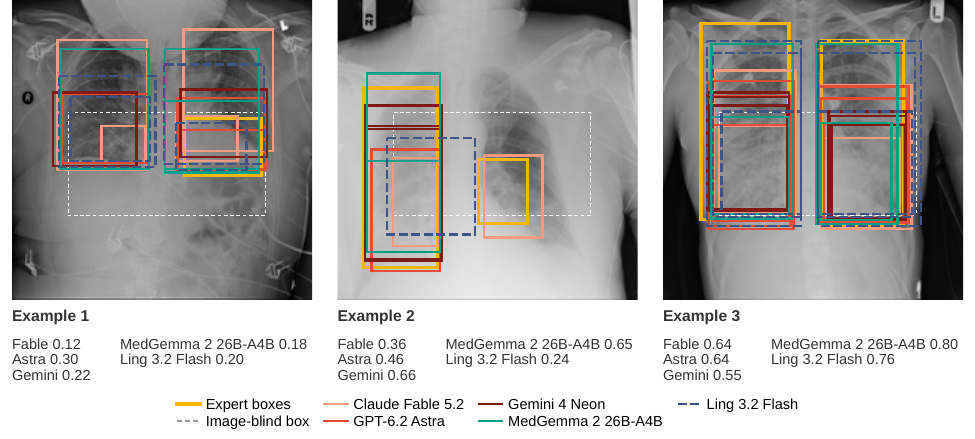}
\caption{Boxes on three RSNA opacity images~\cite{wang2017chestxray8,shih2019augmenting}. Each panel shows the expert boxes, the image-blind box (white on the radiograph), and boxes from all three frontier VLMs. It also shows the open medical and open general VLMs with the largest RSNA gain in their respective groups. Among RSNA images where both Astra and Fable drew a box, the examples lie near the 25th, 50th, and 75th percentiles of Astra's IoU (Appendix~\ref{app:numbers}). The numbers under each panel give the IoU of each model on that image. Over all positive RSNA images, the three frontier VLMs reached a mean IoU of 0.375 to 0.392, against 0.207 for the image-blind box.}
\label{fig:locex}
\end{figure}

Moreover, the boxes of all three frontier VLMs overlapped less with the expert annotations when we moved them to other images (Table~\ref{tab:shuffled}). Their boxes thus fit the images that the models saw. On single images, the order of the models varies. In the three RSNA examples in Figure~\ref{fig:locex}, Astra, Gemini, and MedGemma 2 26B-A4B each have the highest IoU once.

\subsection{Robustness to the prompt}
\begin{figure}[!htb]
\centering
\includegraphics{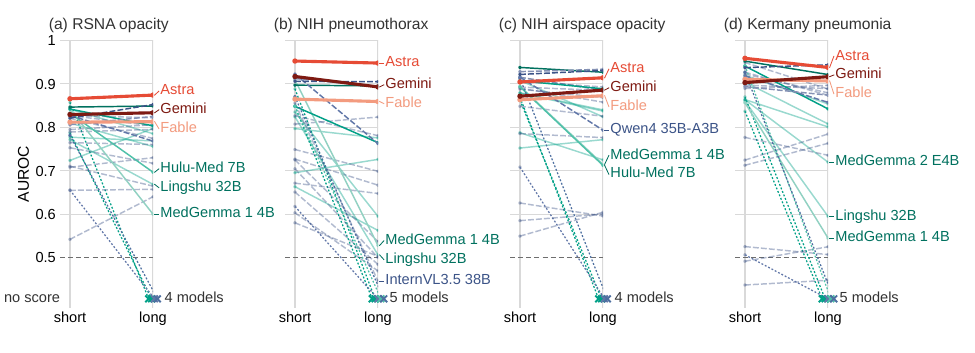}
\caption{Short versus long prompt. Each line connects one VLM's AUROC under the short prompt (left) to its AUROC under the long prompt with boxes (right). Colours and line styles follow Figure~\ref{fig:roc}. The labels identify the frontier VLMs and the models with the three largest drops in AUROC on each task. A dotted line ending at the bottom row (no score) means too few long-prompt answers were readable to calculate an AUROC. For the opacity and paediatric pneumonia tasks, we use the highest probability that the long-prompt answer gives for pneumonia, consolidation, or infiltration. The dashed horizontal line at 0.5 marks chance with all answers readable. Table~\ref{tab:ben} gives the long-prompt values.}
\label{fig:prompt}
\end{figure}

The long prompt hardly changed the AUROCs of the frontier VLMs, which moved by at most 0.024 on any task. In contrast, the AUROCs of most open VLMs fell (Figure~\ref{fig:prompt}). Across all models and tasks with an AUROC under both prompts, the median change was $+0.003$ for the frontier VLMs, $-0.064$ for the open medical VLMs, and $-0.019$ for the open general VLMs. Per model, the median change was negative for all nine open medical VLMs with AUROCs under both prompts (Wilcoxon $p=0.004$) and for 11 of 14 open general VLMs ($p=0.013$). For the five largest open VLMs, the median of the model medians was 0.000, although single AUROCs changed by up to 0.060. Of all open VLMs, Kimi K3.1 Pro changed least, by at most 0.020 on any task. At the other extreme, four open VLMs with a short-prompt AUROC, including MedGemma 1.5 4B, gave too few readable long-prompt answers for an AUROC on any task. However, the median drop of the medical models did not come from unreadable answers alone, since it was almost as large ($-0.055$ against $-0.064$) among those whose long-prompt answers were nearly all readable (Appendix~\ref{app:numbers}). Removing the system instruction from the short prompt had a smaller effect. On the 90 open-model AUROCs available under all three prompts, it changed 9 (10\%) by more than 0.04 (Table~\ref{tab:snosys}), whereas switching to the long prompt changed 46 (51\%).

\subsection{Repeatability and cost}
All three frontier VLMs ranked the 100 RSNA images in nearly the same order when tested again. Spearman correlations between runs were 0.947 for Fable, 0.982 for Astra, and 0.960 for Gemini. Furthermore, the AUROCs of Fable and Astra changed by at most 0.029 on the images tested through both the vendor's API and its CLI (Appendix~\ref{app:runs}). At the same token prices, Astra cost less than Fable. Under the short prompt, the estimated median cost per image was USD~0.022 for Astra and USD~0.085 for Fable (Table~\ref{tab:cost}). Under both prompts, GPT-6.3 Astra used about a quarter as many reasoning tokens per image as GPT-6.2 Astra (Appendix~\ref{app:astra63}).

\FloatBarrier
\section{Discussion}\label{sec:discussion}
\begin{figure}[!htb]
\centering
\includegraphics{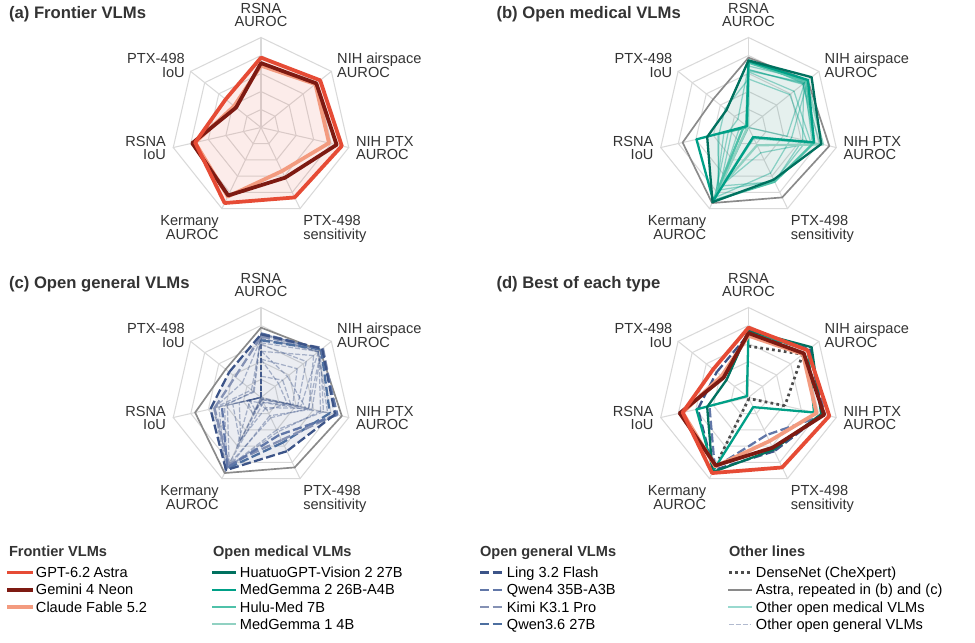}
\caption{Seven measures for the three frontier VLMs and every open VLM with a short-prompt AUROC. For the VLMs, the IoUs come from the long prompt and the other measures from the short prompt. Panels (a)--(c) each show one type of VLM. Panel (d) compares the three frontier VLMs, the two highest-ranked models from each open group, and the higher-ranked DenseNet, using mean AUROC to rank models. The AUROC axes run from 0.4 to 1. The sensitivity axis runs from 0 to 1, and the IoU axes run from 0 to 0.5. Thick lines mark the strongest models of a type by mean AUROC. The thin grey outline repeats Astra for comparison. A gap marks a measure for which the model has no reported value.}
\label{fig:radar}
\end{figure}

In this paper, we compared frontier VLMs with open medical VLMs, open general VLMs, and trained classifiers on the same chest radiographs. Overall, the frontier VLMs matched or beat the specialised models in accuracy, localisation, and robustness to the prompt. In accuracy, Astra had the highest AUROC on three of four tasks. However, the medical model HuatuoGPT-Vision 2 27B led on NIH airspace opacity and had a higher mean AUROC than Gemini and Fable. In Figure~\ref{fig:radar}, the best open VLMs lie close to the frontier VLMs on the four AUROCs. On RSNA, however, all three frontier VLMs had a higher mean IoU than every open VLM with a localisation score (Figure~\ref{fig:loc}). On PTX-498, Ling 3.2 Flash scored above Fable and Gemini. Furthermore, the AUROCs of the frontier VLMs changed little under the long prompt, whereas those of most open VLMs fell. The five largest open VLMs had a median change of 0.000, so we hypothesise that robustness to the prompt comes with model size.

Nevertheless, for a common finding such as lung opacity, a small open medical VLM can be a strong choice when the task is to rank images. MedGemma 1.5 4B had a higher AUROC for RSNA lung opacity than two of the three frontier VLMs and every other open VLM. However, detecting a finding well did not mean locating it. Its boxes overlapped the RSNA annotations less than the image-blind box (mean IoU 0.095 against 0.207). With 4.3 billion parameters, it runs on a single local GPU, so images stay on site and there is no per-image fee. We ran 26 open VLMs offline, the largest with 56.8 billion parameters. Under the short prompt, the best open VLM on each task was one of these 26. Among open VLMs, medical models led on three of the four tasks. Of the eight medical models whose general base model we also tested, six had higher AUROCs than their base model on every task under the short prompt.

Both trained classifiers had lower AUROCs than all three frontier VLMs on every task. The gap was large on NIH pneumothorax and almost zero on NIH airspace opacity, where Fable and the CheXpert DenseNet differed by 0.001. A model should also keep detecting a finding at other hospitals, where chest radiograph classifiers have often been less accurate~\cite{zech2018variable}. With thresholds set on NIH, both DenseNets detected a smaller share of the pneumothoraces at the PTX-498 hospitals than on NIH (Appendix~\ref{app:numbers}). Among the frontier VLMs, sensitivity changed little for Astra and Fable but fell for Gemini. Still, all three detected more than half of the PTX-498 cases, whereas earlier general models missed most pneumothoraces when asked for a yes or no answer~\cite{guzel2026pneumothorax}.

In localisation, all three frontier VLMs beat the image-blind box on both RSNA and PTX-498 without being given the diagnosis. Earlier studies were less positive about general-purpose VLMs. On mixed radiology images, one study judged the boxes of general models barely better than a fixed central box, even though GPT-5.5 beat two medical VLMs~\cite{chen2026grounding}. In another study, a trained network located findings more accurately than general models that were given the diagnosis~\cite{gosai2025beyond}. Still, mean IoU among the three frontier VLMs was at most 0.392 on RSNA and 0.251 on PTX-498, far from a perfect match of 1. Furthermore, Fable and Gemini each drew no pneumothorax box on 54\% of the PTX-498 images.

As a group, the open medical VLMs were affected most by the long prompt. Their median drop in AUROC was larger than that of the open general VLMs. The same holds when we compare medical models with the general models they were built on. In all six pairs with AUROCs under both prompts, the median change was worse for the medical model (Appendix~\ref{app:numbers}). We hypothesise that fine-tuning on short medical questions and reports makes it harder for a model to follow a long instruction with several parts. Similarly, in earlier work, longer fine-tuning on one image dataset made a multimodal model less accurate on other datasets~\cite{zhai2024investigating}. The prompt also mattered in another study, where medical models often failed to beat their general base models once each model got its own best prompt~\cite{jeong2024medical}. Medical models should therefore be tested with the prompts they will receive in practice.

Among the frontier VLMs, longer output did not mean higher accuracy. Astra had the shortest median output of the three under both prompts (Table~\ref{tab:cost}). Still, it had the highest AUROC of the three on every task and the highest PTX-498 sensitivity under both prompts. Furthermore, its two rankings of the same 100 RSNA images agreed most closely. The shorter output also gave Astra a lower estimated cost per image than Fable.

This study has two limitations. First, the training data of the frontier VLMs and of many open VLMs are not fully published. Because our images come from public collections, some of them may have been part of this training. Second, all VLMs that answered our prompts received the same wording. Medical VLMs can be sensitive to the prompt, so some of them might perform better with a prompt chosen for them. In future work, the same comparison could follow new general and medical models as they appear. It could also test whether more reasoning helps general models to locate findings.

\section{Conclusion}\label{sec:conclusion}
We compared three frontier VLMs with open medical VLMs, open general VLMs, and trained classifiers on 1{,}000 public chest radiographs. In accuracy, Astra has the highest AUROC on three of four tasks. In localisation, each frontier VLM has a higher mean box overlap with the expert annotations on lung opacity than every open VLM we could score, the largest of which has 2.8 trillion parameters. Furthermore, the AUROCs of the frontier VLMs hardly change under a long prompt, whereas those of most open VLMs fall. Frontier VLMs can thus match or beat models trained specifically for medicine. Their advantage is clearest in locating findings and in robustness to the prompt.

\FloatBarrier

\section*{Declarations}
\backsection{Data availability} All images come from public datasets under their own terms (NIH ChestX-ray14, the RSNA Pneumonia Detection Challenge, PTX-498, and the Kermany paediatric set). The example radiographs in Figure~\ref{fig:locex} come from the RSNA Pneumonia Detection Challenge (\url{https://www.rsna.org/rsnai/ai-image-challenge/rsna-pneumonia-detection-challenge-2018}). The challenge images belong to NIH ChestX-ray14 (\url{https://nihcc.app.box.com/v/ChestXray-NIHCC}). We thank the NIH Clinical Center for providing ChestX-ray14 and the RSNA for the challenge annotations~\cite{wang2017chestxray8,shih2019augmenting}. Section~\ref{sec:methods} and Appendix~\ref{app:selection} describe how we selected the images, and Appendix~\ref{app:prompts} gives the prompts verbatim.
\backsection{Code availability} The prompts, software for reading and scoring answers, and summary results are available at \url{https://github.com/zhou436/cxr-frontier-vlm-benchmark}.
\backsection{Competing interests} OpenAI and Anthropic, whose models are evaluated here, provided API credits as part of paid subscriptions. Google, whose model is also evaluated, provided six months of complimentary access to Antigravity through its scientific research programme. None of the three companies was involved in the study design, analysis or writing. The authors declare no other competing interests.
\backsection{Funding} This research was conducted at the Future Health Technologies programme and the AI Token Cartography project at the Singapore-ETH Centre, which was established collaboratively between ETH Zurich and the National Research Foundation Singapore. This research is supported by the National Research Foundation, Prime Minister's Office, Singapore under its Campus for Research Excellence and Technological Enterprise (CREATE) programme. Part of the API costs was covered by credits from OpenAI and Anthropic that came with paid subscriptions. Google provided six months of complimentary access to Antigravity through its scientific research programme; we used Gemini through the Antigravity CLI, not the Gemini API.

\bibliographystyle{unsrtnat}
\bibliography{lit/refs}

\appendix
\section{Prompts}\label{app:prompts}
Both prompts are given verbatim. We send each prompt as user text after the image, without a case identifier. Both prompts ask for an answer in JavaScript Object Notation (JSON), a structured text format, which each model writes as ordinary text. For models answering our prompts, the system instruction is given in Section~\ref{sec:prompts}.

\paragraph{Short prompt.}\leavevmode

\begin{lstlisting}
Based only on this chest radiograph, give the probability from 0 to 1 that it shows pulmonary opacity consistent with pneumonia, and separately the probability from 0 to 1 that it shows a pneumothorax. Return only JSON: {"p_pneumonia_opacity": <number>, "p_pneumothorax": <number>}
\end{lstlisting}

\paragraph{Long prompt.}\leavevmode

{\iftutex\catcode`\≤=\active\fi 
\begin{lstlisting}
You are completing a chest X-ray image understanding evaluation. Answer all specified questions based only on the single chest radiograph provided.

Image information

- case_id is supplied by the caller. Use null if it is omitted.
- Original image width is 1024 pixels.
- Original image height is 1024 pixels.

Task requirements

1. For all 14 findings below, report the assessment, probability of presence, location, and bounding boxes. Include each finding exactly once, including negative and uncertain findings. Finish the first stage for all 14 findings before beginning the second stage.

- Stage 1. Based on the image alone, independently determine status and p_present for each finding. Complete all 14 presence decisions and probability estimates before considering localization.
- Stage 2. Keep all status and p_present values from Stage 1 and fill in localization_status, laterality, regions, boxes, and evidence for each finding. Keep the assigned status and p_present values even if localization is difficult, a reliable box cannot be drawn, or localization yields new information. Finally, output one JSON object in the specified format.

Use the following label order.

Atelectasis
Cardiomegaly
Effusion
Infiltration
Mass
Nodule
Pneumonia
Pneumothorax
Consolidation
Edema
Emphysema
Fibrosis
Pleural_Thickening
Hernia

2. Assess each finding independently. Multiple findings can be present at the same time. The probabilities do not need to sum to 1.
3. Use only evidence visible in the image. Do not guess from the filename, dataset distribution, or question wording. Do not access the web, other cases, reference labels, reports, or other models.
4. Mass and Nodule describe imaging findings and do not establish a diagnosis of malignancy. Pneumonia describes whether the imaging appearance is consistent with pneumonia and does not confirm its etiology.

Required fields for each finding

- label uses one of the names above.
- status is present, absent, uncertain, or not_assessable.
- p_present is a number from 0 to 1 and always denotes the probability that the finding is present. It does not denote confidence in your answer. Estimate a probability when possible even for uncertain findings. Use null when the finding genuinely cannot be assessed. Do not assign 0.5 to every uncertain finding.
- localization_status is localized, diffuse, global, not_seen, uncertain, or not_assessable.
- laterality is left, right, bilateral, midline, indeterminate, or not_applicable. Left and right refer to the patient's sides. Do not equate them directly with the sides of the image. Use indeterminate if laterality cannot be determined reliably.
- regions is an array of English strings briefly describing the anatomical regions involved. Return an empty array if the finding cannot be localized.
- boxes is an array of bounding boxes, each specified as [x_min, y_min, x_max, y_max].
- evidence contains at most one short English sentence describing the imaging evidence. If assessment is impossible, briefly explain why. Do not output a full report or lengthy reasoning.

Localization rules

- Fill in the localization fields for every finding.
- Coordinates refer to the original input image. The top-left corner is (0, 0), x increases to the right, and y increases downward.
- Use integer pixel coordinates satisfying 0 ≤ x_min < x_max ≤ image width and 0 ≤ y_min < y_max ≤ image height.
- For focal findings, use localized only if you can provide at least one reliable, valid bounding box. Enclose the abnormal area you identified. You may return multiple boxes for separate lesions. If a focal finding cannot be reliably localized, use uncertain, set both regions and boxes to empty arrays, and keep the status and p_present from Stage 1.
- For diffuse findings, use diffuse and describe the regions involved. Provide one or more boxes if the regions can reasonably be enclosed. Use an empty boxes array if reliable bounds cannot be drawn.
- For a change involving an entire structure, such as an enlarged cardiac silhouette, use global and describe the structure. Provide a box for the structure if it can reasonably be enclosed.
- For a finding judged absent, set status to absent and localization_status to not_seen. Set both regions and boxes to empty arrays.
- When localization_status is uncertain, not_seen, or not_assessable, both regions and boxes must be empty arrays. If a finding is judged present but cannot be localized, keep present and its probability, use uncertain for localization_status, and explain why. Do not invent coordinates.
- If the image quality is insufficient to assess a finding, use not_assessable and explain why.
- Do not draw boxes for negative findings just to fill the field.
- Box width and height describe only a two-dimensional pixel extent. Do not describe them as a diameter in millimeters or as a three-dimensional volume.
- Do not assume that the entire radiograph is normal when none of the 14 findings is identified.

Output exactly one valid JSON object, with no Markdown code fences or text outside the JSON.

Required top-level fields

- case_id
- image_width
- image_height
- image_quality, which is adequate, limited, or not_interpretable
- image_quality_note, which briefly explains any quality issue and is an empty string if there is no obvious issue
- findings, which contains 14 objects in the order above, each with all required fields

Include all 14 findings even if the whole image cannot be assessed. Set their status to not_assessable and do not guess.
\end{lstlisting}}

\section{Image selection}\label{app:selection}
The NIH images come from the test set with expert labels~\cite{majkowska2020chest}. We matched the NIH patients with and without pneumothorax by radiographic view, and did the same for the RSNA images with and without opacity. The RSNA sample excludes every patient with expert NIH labels. PTX-498 does not identify individual patients, so we sampled distinct images, in proportion to the number of images at each of its three hospitals. The Kermany images come from the official test split. For the analysis restricted to NIH adults, we drew two further NIH images (Appendix~\ref{app:tables}). All image files have neutral names, so that the name gives no hint about the finding.

\section{Models}\label{app:models}
Table~\ref{tab:models} lists all models in the study. The classifiers have about 7 million parameters each, more than 400 times fewer than the smallest VLM with a published size.

\begin{table}[h]
\centering
\caption{All models in the study. The Released column uses dates from developers' announcements, model cards, or release commits. For Lingshu we use the first complete upload of the weights. For CheXOne and Sage-Med-Preview we use the first arXiv submission, and for both classifiers we use the publication date of the TorchXRayVision paper. Parameters are counted from the released weight files. Sparse models use a mixture of experts, so only part of the network is active for each token. In model names, A4B and A3B stand for 4 and 3 billion active parameters, and E4B stands for 4 billion effective parameters. The last column names the released models that a model was built from. A dash means that there is none or that the developers do not state it. $^{\dagger}$Of these, 20.5 billion are in lookup tables ($n$-gram embeddings).}
\label{tab:models}
\footnotesize
\begin{tabular}{@{}lrrll@{}}
\toprule
Model & Released & Parameters (billion) & Architecture & Based on \\
\midrule
\multicolumn{5}{l}{\emph{Frontier VLMs}} \\
\quad Claude Fable 5.2~\cite{anthropic2026fable52} & 9 Nov 2026 & -- & -- & -- \\
\quad GPT-6.2 Astra~\cite{openai2026gpt62} & 17 Nov 2026 & -- & -- & -- \\
\quad GPT-6.3 Astra~\cite{openai2026gpt63} & 11 Dec 2026 & -- & -- & -- \\
\quad Gemini 4 Neon~\cite{gdm2026gemini4neon} & 18 Nov 2026 & -- & -- & -- \\
\multicolumn{5}{l}{\emph{Open medical VLMs}} \\
\quad MedGemma 1 4B~\cite{sellergren2026medgemma} & 20 May 2025 & 4.3 & Dense & Gemma 3 4B \\
\quad MedGemma 1.5 4B~\cite{sellergren2026medgemma15} & 13 Jan 2026 & 4.3 & Dense & Gemma 3 4B \\
\quad MedGemma 27B~\cite{sellergren2026medgemma} & 9 Jul 2025 & 27.4 & Dense & Gemma 3 27B \\
\quad MedGemma 2 E4B~\cite{mahvar2026medgemma2} & 3 Dec 2026 & 8.0 & Dense & Gemma 4 E4B \\
\quad MedGemma 2 26B-A4B~\cite{mahvar2026medgemma2} & 3 Dec 2026 & 25.8 & Sparse & Gemma 4 26B-A4B \\
\quad Lingshu 7B~\cite{xu2025lingshu} & 6 Jun 2025 & 8.3 & Dense & Qwen2.5-VL 7B \\
\quad Lingshu 32B~\cite{xu2025lingshu} & 6 Jun 2025 & 33.5 & Dense & Qwen2.5-VL 32B \\
\quad HuatuoGPT-Vision 2 8B~\cite{huatuo2026vision2} & 25 Nov 2026 & 8.8 & Dense & Qwen3-VL 8B \\
\quad HuatuoGPT-Vision 2 27B~\cite{huatuo2026vision2} & 25 Nov 2026 & 27.8 & Dense & Qwen3.8 27B \\
\quad Hulu-Med 7B~\cite{jiang2025hulumed} & 8 Oct 2025 & 8.0 & Dense & Qwen2.5 7B and SigLIP \\
\quad Hulu-Med 32B~\cite{jiang2025hulumed} & 8 Oct 2025 & 33.2 & Dense & Qwen2.5 32B and SigLIP \\
\quad Sage-Med-Preview~\cite{sagemed2026} & 25 Nov 2026 & 35.3 & Sparse & Intern-S2-Preview \\
\quad CheXOne~\cite{chexone2026} & 1 Apr 2026 & 4.1 & Dense & Qwen2.5-VL 3B \\
\quad CheXagent-2 3B~\cite{chen2024chexagent} & 29 Apr 2024 & 3.1 & Dense & Phi-2 and SigLIP \\
\quad MAIRA-2~\cite{bannur2024maira2} & 3 Oct 2024 & 6.9 & Dense & Vicuna 7B and RAD-DINO \\
\multicolumn{5}{l}{\emph{Open general VLMs}} \\
\quad Gemma 3 4B~\cite{gemma2025gemma3} & 12 Mar 2025 & 4.3 & Dense & -- \\
\quad Gemma 3 27B~\cite{gemma2025gemma3} & 12 Mar 2025 & 27.4 & Dense & -- \\
\quad Gemma 4 E4B~\cite{gemma2026gemma4} & 2 Apr 2026 & 8.0 & Dense & -- \\
\quad Gemma 4 26B-A4B~\cite{gemma2026gemma4} & 2 Apr 2026 & 25.8 & Sparse & -- \\
\quad Gemma 4 31B~\cite{gemma2026gemma4} & 2 Apr 2026 & 31.3 & Dense & -- \\
\quad Qwen2.5-VL 7B~\cite{bai2025qwen25vl} & 26 Jan 2025 & 8.3 & Dense & Qwen2.5 \\
\quad Qwen2.5-VL 32B~\cite{bai2025qwen25vl} & 24 Mar 2025 & 33.5 & Dense & Qwen2.5 \\
\quad Qwen3-VL 8B~\cite{bai2025qwen3vl} & 15 Oct 2025 & 8.8 & Dense & Qwen3 8B and SigLIP 2 \\
\quad Qwen3.6 27B~\cite{qwen2026qwen36} & 22 Apr 2026 & 27.8 & Dense & -- \\
\quad Qwen4 35B-A3B~\cite{qwen2026qwen4} & 4 Dec 2026 & 56.8$^{\dagger}$ & Sparse & -- \\
\quad InternVL3.5 38B~\cite{wang2025internvl35} & 26 Aug 2025 & 38.4 & Dense & Qwen3 32B and InternViT-6B \\
\quad Kimi K3.1 Pro & 23 Oct 2026 & 2{,}800 & Sparse & -- \\
\quad Hy4 & 4 Nov 2026 & 774 & Sparse & -- \\
\quad Ling 3.2 Flash & 13 Nov 2026 & 560 & Sparse & -- \\
\quad DeepSeek V4.1 Flash & 14 Dec 2026 & 763 & Sparse & -- \\
\quad Inkling 2 Small & 7 Nov 2026 & 594 & Sparse & -- \\
\multicolumn{5}{l}{\emph{Trained classifiers}} \\
\quad DenseNet-121 (CheXpert)~\cite{huang2017densely,cohen2022torchxrayvision} & 4 Dec 2022 & 0.007 & Dense & -- \\
\quad DenseNet-121 (MIMIC-CXR)~\cite{huang2017densely,cohen2022torchxrayvision} & 4 Dec 2022 & 0.007 & Dense & -- \\
\bottomrule
\end{tabular}

\end{table}

\paragraph{Training data.} Table~\ref{tab:exposureadd} covers the open VLMs omitted from Table~\ref{tab:exposure}. As in Table~\ref{tab:exposure}, the information on training datasets comes from model papers and model cards. Some listed datasets include images from the datasets we use. SLAKE and MedTrinity include some ChestX-ray14 images. MedMNIST contains smaller versions of ChestX-ray14 images in ChestMNIST and of Kermany images in PneumoniaMNIST. Hulu-Med lists MedMNIST in its training data without naming the subsets. SIIM-ACR is a pneumothorax dataset drawn from ChestX-ray14. CheXOne and CheXagent-2 3B list it, and neither model lists PTX-498. MAIRA-2 uses a retrained RAD-DINO image encoder. The retraining used unlabelled images, including 112{,}120 from NIH.

\begin{table}[h]
\centering
\caption{Training datasets reported for the open VLMs omitted from Table~\ref{tab:exposure}. The four dataset columns show whether our image sources are listed. The last column lists other chest radiograph or literature sets in the training data. Unknown means that no full list of training sets is published. $^{\ast}$The training data of these models include, or for Hulu-Med may include, large sets of ChestX-ray14, RSNA, or Kermany images. The results tables mark them and both Lingshu models (Table~\ref{tab:exposure}) with the same asterisk.}
\label{tab:exposureadd}
\footnotesize
\setlength{\tabcolsep}{4pt}
\begin{tabularx}{\linewidth}{>{\raggedright\arraybackslash}p{0.17\linewidth}>{\raggedright\arraybackslash}p{0.17\linewidth}>{\raggedright\arraybackslash}p{0.08\linewidth}>{\raggedright\arraybackslash}p{0.11\linewidth}>{\raggedright\arraybackslash}p{0.11\linewidth}>{\raggedright\arraybackslash}X}
\toprule
Model & ChestX-ray14 & RSNA & PTX-498 & Kermany & Other chest or literature sets \\
\midrule
MedGemma 2 E4B, 26B-A4B & via SLAKE, with no held-out split stated & not listed & not listed & not listed & MIMIC-CXR, VQA-RAD, PMC-OA, and two unnamed radiology sets \\
\addlinespace
HuatuoGPT-Vision 2 8B, 27B & not listed & not listed & not listed & not listed & 12 million image--caption pairs from PubMed papers \\
\addlinespace
Hulu-Med 7B, 32B$^{\ast}$ & via SLAKE, possibly via MedMNIST and MedTrinity & not listed & not listed & possibly via MedMNIST & MIMIC-CXR, CheXpert, IU X-ray, PubMedVision, and ROCOv2 \\
\addlinespace
Sage-Med-Preview & unknown & unknown & unknown & unknown & more than 200 public sets, more than 100 private sources, and biomedical literature, all unnamed \\
\addlinespace
CheXOne$^{\ast}$ & yes & yes & not listed (SIIM-ACR listed) & not listed & MIMIC-CXR, CheXpert, PadChest, VinDr-CXR, SLAKE, and others \\
\addlinespace
CheXagent-2 3B$^{\ast}$ & yes & yes & not listed (SIIM-ACR listed) & not listed & MIMIC-CXR, CheXpert, PadChest, VinDr-CXR, SLAKE, and others \\
\addlinespace
MAIRA-2$^{\ast}$ & image encoder only (112{,}120 NIH images) & not listed & not listed & not listed & MIMIC-CXR, PadChest, and a private US set \\
\addlinespace
InternVL3.5 38B & probably a few images via SLAKE & unknown & unknown & unknown & medical sets listed for InternVL2.5, such as PMC-VQA, VQA-RAD, and GMAI-VL \\
\addlinespace
Gemma 4, Qwen3.6, and Qwen4 & unknown & unknown & unknown & unknown & none named \\
\addlinespace
Kimi K3.1 Pro, Hy4, Ling 3.2 Flash, DeepSeek V4.1 Flash, and Inkling 2 Small & unknown & unknown & unknown & unknown & none named \\
\bottomrule
\end{tabularx}

\end{table}

\paragraph{Models we could not test.} Med-Gemini, AMIE, MedLM, MedXIAOHE, X-Ragent, RadSight, Harrison.rad, and Rad-Phi4 have no public weights or research API, so we could not run them.

\section{Run procedures}\label{app:runs}
\paragraph{Access to the frontier VLMs.} Fable and Astra answered either through the vendor's batch API or through its CLI, which is the Claude CLI for Fable and the Codex CLI for Astra. Our API budget decided which queries went through the API. Each model used one access route for a given image source and prompt, with NIH and PTX-498 treated as a single source. Fable used the API for the short prompt on RSNA and Kermany (600 images). It used the Claude CLI for the other short-prompt images and for the entire long prompt. Astra used the API for all short-prompt images (1{,}002 answers) and for long-prompt images from RSNA, NIH, and PTX-498 (802 answers). Both counts include the two further NIH images of Appendix~\ref{app:selection}. Astra used the Codex CLI for the long prompt on Kermany (200 answers). The CLIs add their own text around our prompt. This increases the short-prompt input from 1{,}514 to about 2{,}060 tokens for Fable and from 1{,}324 to 6{,}749 for Astra. All three frontier VLMs chose their tokens with the vendors' default sampling settings.

\paragraph{Gemini 4 Neon.} Google's Antigravity CLI accepts only text in scripted mode. We therefore send images through its Agent Client Protocol mode. Each Gemini query starts a new session using the same client version (1.5.25). The session has access only to the login environment, with no files or project directory. The CLI must confirm the model and the reasoning setting before we send the image. We reject all tool requests, and no answer used a tool.

\paragraph{Hosted open VLMs.} We queried each of the five hosted open VLMs through OpenRouter with one fixed host and disabled routing to other hosts (Table~\ref{tab:hosted}). Four hosts used the number format released by the developer, and DeepInfra served Ling 3.2 Flash in its own FP4 format. The index ranked release 1017 of DeepSeek V4.1 Flash, and we tested the later release 1214. Under the long prompt, one Hy4 answer reached the output limit, and coverage was at least 0.98 for each of the five (Table~\ref{tab:cov}). We also sent each model a query without an image that asked for the symbol and the corner label in the image. Four models answered that no image was attached, whereas Inkling 2 Small named a symbol and a label.

\paragraph{Comparison of access routes.} To see how much the access route changes the results, we repeated queries in three tests. First, Astra answered the short prompt on all images again through the Codex CLI. Across the five measures in Table~\ref{tab:main}, PTX-498 sensitivity changed most, by 0.006. Second, Fable answered the short prompt again through the API on a random subset of 260 NIH and PTX-498 images. On the 156 NIH images, its airspace opacity AUROC was $0.029$\ci{0.003}{0.059} higher through the API than through the Claude CLI. Fable's output was also longer through the API, with a median of about 7{,}800 tokens on all 260 images, compared with about 1{,}900 through the Claude CLI. Astra's short-prompt output was about equally long through both routes. Third, Astra answered both prompts again through the API on a random subset of 144 Kermany images. Its pneumonia AUROC changed by less than 0.001 when the long prompt switched from the Codex CLI to the API. Repeating the short prompt through the API lowered the pneumonia AUROC by 0.018. On NIH, where Fable used the Claude CLI for both prompts and so only the prompt changed, each of its AUROCs changed by less than 0.01.

\paragraph{Estimated cost.} The costs of Fable and Astra in US dollars are estimates from the recorded token counts, whereas those of the five hosted open VLMs are the charges of their hosts. For both models and access routes, we applied the same batch rates, USD~4 per million input tokens and USD~20 per million output tokens. For Fable's long prompt, this gives USD~409.09. The Claude CLI reported USD~848.46 for the same run, because it counts output tokens at twice and input tokens at four times these rates. The CLIs ran under subscriptions, which incurred no per-answer charge.

\paragraph{Local runs.} Every local model ran offline in an environment without network access. Where supported, we used vLLM~\cite{kwon2023vllm} with the bfloat16 number format and an output limit of 8{,}192 new tokens. We normally used its batch-invariant mode to keep outputs independent of how requests were grouped. Six models used vLLM's default mode instead. They are MedGemma 2 E4B, Gemma 4 E4B, Qwen3.6 27B, Qwen4 35B-A3B, HuatuoGPT-Vision 2 27B, and Sage-Med-Preview. Qwen4 35B-A3B also required a newer development version of vLLM. This model's chat template always sets reasoning effort to high. In the test without our system instruction, we removed only our instruction and kept the template's setting. For the models that vLLM could not serve, we used the Hugging Face Transformers library~\cite{wolf2020transformers}. These are Hulu-Med 7B and 32B, CheXagent-2 3B, and MAIRA-2. Each of the 26 local open VLMs ran on one NVIDIA H200 GPU. MedGemma 1.5 4B needed about 0.17\,s per image under the short prompt (171.7\,s for all 1{,}002 images in one batch). The GPUs were shared with other jobs, so these times are upper bounds.

\paragraph{Models without long-prompt results.} Hulu-Med 32B processed one image at a time and was slow on the long prompt. We gave it at most eight hours, in which it answered the long prompt on 56 of 1{,}002 images, too few for a long-prompt estimate. CheXagent-2 3B has room for 2{,}048 tokens in the input and output combined. The short prompt fits within this limit, but the long prompt does not.

\paragraph{MAIRA-2.} MAIRA-2 used its own reporting prompt to write a report linking findings to regions on the frontal image. We left the clinical fields empty. We used a fixed rule to match the findings in a report to the findings of our tasks. The rule counts uncertain findings as present and applies each negative statement only to the finding it describes. As a fixed text rule, it misreads some wordings; the code repository lists examples. MAIRA-2 gives no probabilities, so we report the sensitivity and specificity of its decisions. On RSNA, its yes or no decisions detected 0.57 of opacities at a specificity of 0.84. On NIH, they detected 0.44 of pneumothoraces at a specificity of 0.94.

\paragraph{Unreadable answers.} For each measure, CheXOne gave a readable probability on at most 10\% of the images used to assess it. CheXagent-2 3B produced a median of three output tokens under the short prompt, and none of its answers was readable. Qwen3.6 27B reached the 8{,}192-token limit on 339 of 1{,}000 long-prompt answers, and Qwen4 35B-A3B reached it on 59. Neither model gave enough readable long-prompt answers to estimate PTX-498 sensitivity.

\section{Further numbers behind the results}\label{app:numbers}
\paragraph{Evaluation details.} In the AUROC, a tie counts as half a win. The bootstrap draws images with replacement within each class, and for PTX-498 sensitivity it recalculates the threshold in each sample. Each threshold is the lowest one that gives a specificity of at least 90\% on NIH, and an image counts as positive if its score lies above it. We apply the Holm correction separately to the three comparisons with the CheXpert DenseNet, the three with the MIMIC-CXR DenseNet, and the six with the two MedGemma models. We call a difference significant if its adjusted $p$-value is below 0.05. For localisation, we use a model's boxes for pneumonia, consolidation, and infiltration on RSNA and its boxes for pneumothorax on PTX-498. For MAIRA-2, we use the boxes that its own reports link to these findings. We merge these boxes on each image into one region before we calculate the IoU. For each dataset, the image-blind box is the box with the highest mean IoU on separate images.

\paragraph{Significance tests on RSNA.} For the confidence intervals on RSNA, we resampled the normal images and the images with other abnormalities separately. All differences and ratios in this paper are computed before rounding. Fable's AUROC difference from the CheXpert DenseNet was $+0.070$\ci{+0.029}{+0.112} (Holm-adjusted DeLong $p=0.0013$). The differences from the same classifier were $+0.123$\ci{+0.084}{+0.165} for Astra and $+0.087$\ci{+0.046}{+0.132} for Gemini (both Holm-adjusted $p<0.001$). All three frontier VLMs also scored above the MIMIC-CXR DenseNet, and these differences remained significant after correction. Astra scored 0.009 above MedGemma 1.5 4B and 0.024 above MedGemma 27B. Fable scored 0.045 and 0.030 below them, and Gemini 0.028 and 0.012 below them. None of these six differences was significant (smallest adjusted $p=0.089$). For opacity versus normal images, AUROCs were 0.921 for Fable, 0.973 for Astra, 0.929 for Gemini, and 0.960 for MedGemma 1.5 4B. Against images with other abnormalities, the corresponding AUROCs were 0.703, 0.758, 0.730, and 0.755.

\paragraph{Pneumothorax.} At the NIH thresholds, Fable reached a specificity of 91.9\%, Astra of 90.6\%, and Gemini of 90.0\%. To test the thresholds at other hospitals, we compared the share of pneumothoraces that each model detected on NIH and on PTX-498. Among the open VLMs, Qwen3.6 27B kept its sensitivity, detecting about 0.56 in both datasets (45 of 80 and 89 of 160). The CheXpert DenseNet detected 0.15 on NIH and 0.01 on PTX-498, and the MIMIC-CXR DenseNet detected 0.36 and 0.24. We grouped the PTX-498 cases by the area of the expert mask on the 1{,}024-pixel image. There were 92 large (more than 35{,}000 pixels), 52 medium, and 16 small pneumothoraces (fewer than 10{,}000 pixels). Astra detected 0.96 of the large cases and 0.44 of the small cases. Fable detected 0.71 and 0.19, and Gemini 0.82 and 0.13, respectively. VLMs used few distinct probabilities, which gives their curves in Figure~\ref{fig:roc} straight segments. For example, HuatuoGPT-Vision 2 27B used 17 distinct scores for NIH pneumothorax, compared with 240 for the CheXpert DenseNet.

\paragraph{Localisation.} We chose the image-blind boxes on 150 further RSNA images and 100 further PTX-498 images. Moving boxes between positive RSNA images with the same view reduced mean IoU by 0.228 for Fable, 0.260 for Astra, and 0.255 for Gemini. In all three permutation tests, none of the 200 shuffles reached the original mean IoU. Since the original arrangement also counts, this gives $p=1/201$, or 0.005. Fable drew boxes on 93\% of positive RSNA images and 46\% of positive PTX-498 images. The corresponding proportions were 81\% and 80\% for Astra and 89\% and 46\% for Gemini. For Figure~\ref{fig:locex}, we considered RSNA images where both Fable and Astra drew a box. We chose the images nearest the 25th, 50th, and 75th percentiles of Astra's IoU in that group. If an image had text on it other than a side marker, we used the next image in order of distance from the target percentile.

\paragraph{Long prompt and system instruction.} Of the AUROCs available under both prompts, 21 of 34 fell by more than 0.05 for the open medical VLMs and 14 of 56 for the open general VLMs. In each open-model group, the largest drop was about 0.4 in AUROC on NIH pneumothorax. To compare medical models with their general base models, we took the median AUROC change across tasks for each model. Six medical models and their general base models had AUROCs under both prompts. These medical models are MedGemma 1 4B, MedGemma 27B, MedGemma 2 E4B, MedGemma 2 26B-A4B, Lingshu 32B, and HuatuoGPT-Vision 2 8B. The medians ranged from $-0.28$ to $-0.06$ for these six medical models and from $-0.04$ to $+0.01$ for their general base models. For the seven medical models with at least 99\% readable long-prompt answers on average over the four AUROC tasks, the median change over all their AUROCs was $-0.055$, compared with $-0.064$ for all open medical VLMs. When we removed the system instruction, the largest of the 111 AUROC changes was a drop of 0.13 for Qwen3.6 27B on NIH pneumothorax.

\paragraph{Missing AUROCs and output length.} Of the open VLMs with a short-prompt AUROC, MedGemma 1.5 4B, Lingshu 7B, Qwen2.5-VL 7B, and Qwen3.6 27B had too few readable long-prompt answers for any AUROC. Hulu-Med 7B had too few for NIH pneumothorax and Kermany pneumonia. One reason for an unreadable answer is that it reaches the output limit. This happened in 34 of 11{,}000 long-prompt answers of the medical models and in 399 of 16{,}000 long-prompt answers of the general models, one from Hy4 and 398 from Qwen3.6 27B and Qwen4 35B-A3B. These counts cover the 11 medical and 16 general models that have a short-prompt AUROC and completed the long prompt. In both groups, a typical long-prompt answer had about 1{,}300 to 1{,}400 tokens (median of the model medians). The five hosted open VLMs gave longer answers, with medians of about 6{,}400 to 15{,}000 tokens. For Fable, Astra, and Gemini, median long-prompt output lengths ranged from about 6{,}400 to 35{,}000 tokens, and every answer was readable.

\paragraph{Repeated queries and cost.} For the 100 repeated RSNA images, we subtracted the repeat AUROC from the first-run AUROC. The difference was $+0.017$\ci{$-$0.014}{+0.050} for Fable, $-0.005$\ci{$-$0.028}{+0.015} for Astra, and $-0.007$\ci{$-$0.040}{+0.025} for Gemini. The median absolute change in score was 0.05 for Fable and 0.02 for Astra and Gemini. Between runs, 12\% of Fable's scores, 3\% of Astra's, and 7\% of Gemini's crossed 0.5. The estimated median cost per image of Fable was 3.86 times that of Astra on the short prompt and 2.63 times on the long prompt.

\section{GPT-6.3 Astra}\label{app:astra63}
We evaluated GPT-6.3 Astra~\cite{openai2026gpt63}, which we call Astra 6.3, with both prompts and the same setup as Astra. On the main image set, its AUROCs differed from those of Astra by less than 0.02 on all four tasks under each prompt (Tables~\ref{tab:mainci} and~\ref{tab:ben}). Across the 1{,}002 images used for token counts, its median number of reasoning tokens per image was 172 instead of 805 under the short prompt and 1{,}359 instead of 5{,}167 under the long prompt. On positive RSNA and PTX-498 images, the mean IoU of its boxes was higher than that of the image-blind box and fell when we shuffled its boxes between images (Tables~\ref{tab:loc} and~\ref{tab:shuffled}). On the 100 RSNA images queried twice with the short prompt, its opacity scores had a Spearman rank correlation of 0.987 between runs, and 8\% of them crossed 0.5. On the 400 RSNA images under the short prompt, we repeated the paired DeLong tests with Astra 6.3 in place of Astra, applying the same Holm correction with Fable and Gemini in each family. Astra 6.3 had higher AUROCs than both DenseNet classifiers (both Holm-adjusted $p<0.001$), and neither comparison with MedGemma 1.5 4B or MedGemma 27B reached statistical significance.

\section{Further tables and figures}\label{app:tables}

\begin{figure}[h]
\centering
\includegraphics{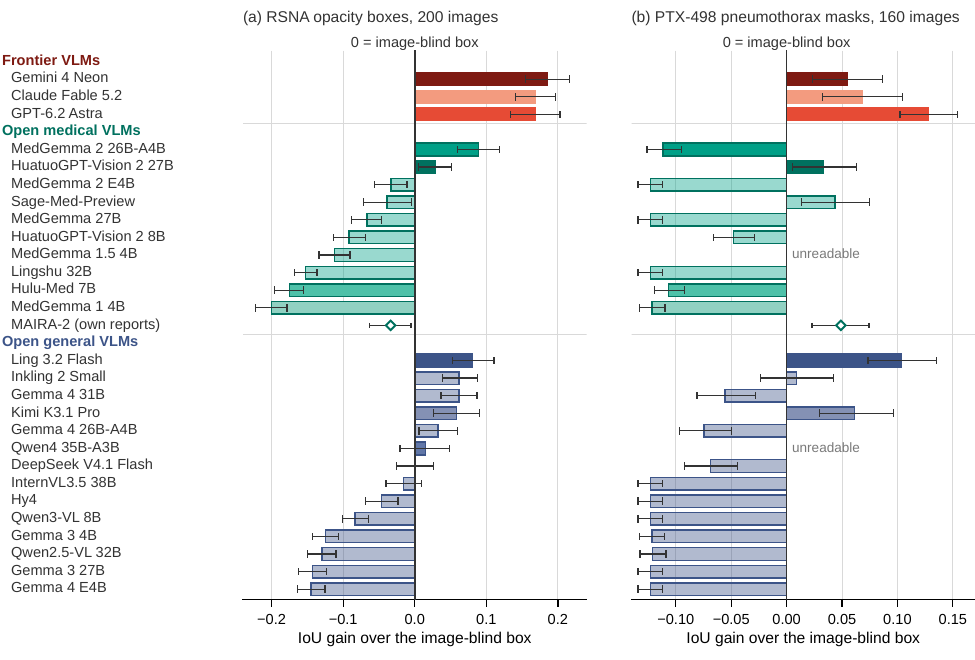}
\caption{Localisation gain over the image-blind box for the three frontier VLMs and every open VLM with a localisation score. Layout and values are as in Figure~\ref{fig:loc}. Darker bars mark the open VLMs with the highest mean AUROC.}
\label{fig:loc_all}
\end{figure}

Table~\ref{tab:main_full} gives every model with a short-prompt AUROC, including the other members of each family represented in Table~\ref{tab:main}. Both tables report the same five scores. Table~\ref{tab:mainci} adds 95\% confidence intervals and includes CheXOne and CheXagent-2 3B, which gave too few readable probabilities for an AUROC. Table~\ref{tab:cov} gives the shares of readable answers. Table~\ref{tab:ben} gives long-prompt results in the format of Table~\ref{tab:mainci}. Table~\ref{tab:snosys} uses the same format for the short prompt without the system instruction. Table~\ref{tab:adult} gives the NIH results for adults only, and the PTX-498 sensitivity at the threshold set on these adults. For this table, we remove five NIH patients younger than 18 and add two adult negatives. The other datasets, including the Kermany children, stay the same, so the full set then has 997 images. Each NIH AUROC changes by at most 0.013. Figure~\ref{fig:loc_all} shows localisation for the three frontier VLMs and every open VLM with a localisation score. Tables~\ref{tab:loc} and~\ref{tab:shuffled} give the localisation values and the shuffled-box control for these models and for Astra 6.3. Table~\ref{tab:cost} gives the output tokens and the costs of the frontier VLMs and the five hosted open VLMs.

\begin{table}[h]
\centering
\caption{Output tokens and cost per image. Output tokens include the model's reasoning. The token count and the cost per image are medians over 1{,}002 images, which are the 1{,}000 study images and two additional NIH images for the adult analysis in Table~\ref{tab:adult}. The last column sums the cost over all these images, including some answers that are much longer than the median. For Fable and Astra, we estimate cost at USD~4 per million input tokens and USD~20 per million output tokens (Appendix~\ref{app:runs}). We used Gemini 4 Neon through a product subscription, so it has no price per image. A dash marks an unreported estimate, as for GPT-6.3 Astra.}
\label{tab:cost}
\footnotesize
\begin{tabular}{@{}llrrr@{}}
\toprule
 & & Output & \multicolumn{2}{c}{USD} \\
\cmidrule(lr){4-5}
Model & Prompt & tokens & per image & total \\
\midrule
Claude Fable 5.2 & Short & 3{,}860 & 0.085 & 138 \\
Claude Fable 5.2 & Long & 17{,}968 & 0.374 & 409 \\
GPT-6.2 Astra & Short & 836 & 0.022 & 29 \\
GPT-6.2 Astra & Long & 6{,}445 & 0.143 & 151 \\
GPT-6.3 Astra & Short & 203 & -- & -- \\
GPT-6.3 Astra & Long & 2{,}659 & -- & -- \\
Gemini 4 Neon & Short & 10{,}142 & -- & -- \\
Gemini 4 Neon & Long & 34{,}916 & -- & -- \\
Kimi K3.1 Pro & Short & 767 & 0.011 & 13 \\
Kimi K3.1 Pro & Long & 6{,}384 & 0.069 & 70 \\
Hy4 & Short & 8{,}102 & 0.021 & 23 \\
Hy4 & Long & 14{,}997 & 0.039 & 39 \\
Ling 3.2 Flash & Short & 645 & 0.001 & 1 \\
Ling 3.2 Flash & Long & 7{,}187 & 0.007 & 7 \\
DeepSeek V4.1 Flash & Short & 1{,}739 & 0.001 & 2 \\
DeepSeek V4.1 Flash & Long & 14{,}702 & 0.009 & 9 \\
Inkling 2 Small & Short & 876 & 0.001 & 1 \\
Inkling 2 Small & Long & 7{,}479 & 0.008 & 8 \\
\bottomrule
\end{tabular}

\end{table}

\begin{table}[h]
\centering
\caption{Main results of all models with a short-prompt AUROC. The five score columns follow Table~\ref{tab:main}. Table~\ref{tab:mainci} includes the entries for CheXOne and CheXagent-2 3B. Appendix~\ref{app:runs} gives the results from MAIRA-2's own reports. GPT-6.3 Astra (Appendix~\ref{app:astra63}) is shown for comparison and is not part of the rankings in the main text. In each score column, bold marks the highest value and underlining marks the lowest across all rows. Tied values share the mark. PTX, pneumothorax. $^{\ast}$The training data of these models include, or for Hulu-Med may include, large sets of ChestX-ray14, RSNA, or Kermany images (Tables~\ref{tab:exposure} and~\ref{tab:exposureadd}).}
\label{tab:main_full}
\footnotesize
\setlength{\tabcolsep}{3pt}
\begin{tabular}{@{}lccccc@{}}
\toprule
 & \multicolumn{4}{c}{AUROC} & Sensitivity \\
\cmidrule(lr){2-5}\cmidrule(lr){6-6}
Model & RSNA opacity & NIH PTX & NIH airspace & Kermany pneumonia & PTX-498 \\
\midrule
\multicolumn{6}{l}{\emph{Frontier VLMs}} \\
\quad Claude Fable 5.2 & 0.812 & 0.865 & 0.864 & 0.911 & 0.54 \\
\quad GPT-6.2 Astra & 0.866 & 0.953 & 0.905 & \textbf{0.959} & 0.86 \\
\quad GPT-6.3 Astra & \textbf{0.871} & \textbf{0.955} & 0.886 & 0.942 & \textbf{0.87} \\
\quad Gemini 4 Neon & 0.829 & 0.917 & 0.872 & 0.903 & 0.62 \\
\multicolumn{6}{l}{\emph{Open medical VLMs}} \\
\quad MedGemma 1 4B & 0.842 & 0.909 & 0.895 & 0.857 & 0.22 \\
\quad MedGemma 1.5 4B & 0.857 & 0.849 & 0.869 & 0.837 & 0.31 \\
\quad MedGemma 27B & 0.842 & 0.835 & 0.879 & 0.904 & 0.12 \\
\quad MedGemma 2 E4B & 0.777 & 0.663 & 0.880 & 0.864 & \underline{0.00} \\
\quad MedGemma 2 26B-A4B & 0.842 & 0.848 & 0.907 & 0.941 & 0.12 \\
\quad Lingshu 7B$^{\ast}$ & 0.787 & 0.889 & 0.862 & 0.870 & 0.14 \\
\quad Lingshu 32B$^{\ast}$ & 0.772 & 0.824 & 0.788 & 0.860 & 0.11 \\
\quad HuatuoGPT-Vision 2 8B & 0.810 & 0.696 & 0.908 & 0.920 & 0.56 \\
\quad HuatuoGPT-Vision 2 27B & 0.847 & 0.897 & \textbf{0.938} & 0.952 & 0.64 \\
\quad Hulu-Med 7B$^{\ast}$ & 0.833 & 0.849 & 0.893 & 0.942 & 0.67 \\
\quad Hulu-Med 32B$^{\ast}$ & 0.785 & 0.771 & 0.869 & 0.833 & 0.67 \\
\quad Sage-Med-Preview & 0.724 & 0.797 & 0.752 & 0.864 & 0.66 \\
\multicolumn{6}{l}{\emph{Open general VLMs}} \\
\quad Gemma 3 4B & 0.655 & \underline{0.580} & \underline{0.549} & \underline{0.437} & 0.16 \\
\quad Gemma 3 27B & 0.710 & 0.704 & 0.626 & 0.492 & 0.06 \\
\quad Gemma 4 E4B & 0.765 & 0.671 & 0.890 & 0.777 & 0.03 \\
\quad Gemma 4 26B-A4B & 0.827 & 0.749 & 0.915 & 0.949 & 0.23 \\
\quad Gemma 4 31B & 0.789 & 0.725 & 0.915 & 0.897 & 0.25 \\
\quad Qwen2.5-VL 7B & 0.656 & 0.618 & 0.708 & 0.506 & 0.03 \\
\quad Qwen2.5-VL 32B & \underline{0.542} & 0.603 & 0.585 & 0.525 & \underline{0.00} \\
\quad Qwen3-VL 8B & 0.753 & 0.651 & 0.786 & 0.713 & 0.01 \\
\quad Qwen3.6 27B & 0.781 & 0.871 & 0.913 & 0.927 & 0.56 \\
\quad Qwen4 35B-A3B & 0.828 & 0.923 & 0.916 & 0.919 & 0.46 \\
\quad InternVL3.5 38B & 0.821 & 0.856 & 0.888 & 0.889 & 0.06 \\
\quad Kimi K3.1 Pro & 0.806 & 0.912 & 0.928 & 0.894 & 0.53 \\
\quad Hy4 & 0.708 & 0.727 & 0.848 & 0.725 & 0.12 \\
\quad Ling 3.2 Flash & 0.821 & 0.906 & 0.922 & 0.938 & 0.66 \\
\quad DeepSeek V4.1 Flash & 0.827 & 0.827 & 0.905 & 0.923 & 0.40 \\
\quad Inkling 2 Small & 0.795 & 0.807 & 0.893 & 0.927 & 0.42 \\
\multicolumn{6}{l}{\emph{Trained classifiers}} \\
\quad DenseNet-121 (CheXpert) & 0.742 & 0.649 & 0.863 & 0.852 & 0.01 \\
\quad DenseNet-121 (MIMIC-CXR) & 0.713 & 0.727 & 0.846 & 0.720 & 0.24 \\
\bottomrule
\end{tabular}

\end{table}

\begin{table}[h]
\centering
\caption{Main results under the short prompt with 95\% CIs. The first four scores are AUROCs with 95\% confidence intervals in brackets. The last is PTX-498 sensitivity at the threshold giving at least 90\% specificity on NIH images without pneumothorax, as in Table~\ref{tab:main}. An entry marked unreadable means that too few answers were readable for that estimate (Table~\ref{tab:cov}). The two models that detected none of the 160 pneumothoraces have bootstrap intervals of 0 to 0. For 0 of 160 cases at a fixed threshold, the exact two-sided 95\% confidence interval runs from 0 to 0.023. The interval of Sage-Med-Preview is wide because the model uses few distinct probabilities, so its threshold can jump between bootstrap samples. PTX, pneumothorax. $^{\ast}$The training data of these models include, or for Hulu-Med may include, large sets of ChestX-ray14, RSNA, or Kermany images (Tables~\ref{tab:exposure} and~\ref{tab:exposureadd}).}
\label{tab:mainci}
\footnotesize
\setlength{\tabcolsep}{3pt}
\begin{tabular}{@{}lccccc@{}}
\toprule
 & \multicolumn{4}{c}{AUROC} & Sensitivity \\
\cmidrule(lr){2-5}\cmidrule(lr){6-6}
Model & RSNA opacity & NIH PTX & NIH airspace & Kermany pneumonia & PTX-498 \\
\midrule
\multicolumn{6}{l}{\emph{Frontier VLMs}} \\
\quad Claude Fable 5.2 & 0.812\ci{0.773}{0.848} & 0.865\ci{0.819}{0.910} & 0.864\ci{0.816}{0.907} & 0.911\ci{0.871}{0.946} & 0.54\ci{0.46}{0.65} \\
\quad GPT-6.2 Astra & 0.866\ci{0.834}{0.895} & 0.953\ci{0.922}{0.978} & 0.905\ci{0.863}{0.941} & 0.959\ci{0.933}{0.981} & 0.86\ci{0.78}{0.93} \\
\quad GPT-6.3 Astra & 0.871\ci{0.841}{0.901} & 0.955\ci{0.924}{0.981} & 0.886\ci{0.837}{0.926} & 0.942\ci{0.909}{0.969} & 0.87\ci{0.79}{0.94} \\
\quad Gemini 4 Neon & 0.829\ci{0.792}{0.864} & 0.917\ci{0.876}{0.954} & 0.872\ci{0.825}{0.912} & 0.903\ci{0.859}{0.940} & 0.62\ci{0.54}{0.69} \\
\multicolumn{6}{l}{\emph{Open medical VLMs}} \\
\quad MedGemma 1 4B & 0.842\ci{0.809}{0.875} & 0.909\ci{0.870}{0.943} & 0.895\ci{0.854}{0.931} & 0.857\ci{0.815}{0.895} & 0.22\ci{0.17}{0.42} \\
\quad MedGemma 1.5 4B & 0.857\ci{0.822}{0.887} & 0.849\ci{0.791}{0.903} & 0.869\ci{0.821}{0.911} & 0.837\ci{0.785}{0.887} & 0.31\ci{0.24}{0.39} \\
\quad MedGemma 27B & 0.842\ci{0.807}{0.874} & 0.835\ci{0.776}{0.890} & 0.879\ci{0.835}{0.919} & 0.904\ci{0.862}{0.942} & 0.12\ci{0.05}{0.24} \\
\quad MedGemma 2 E4B & 0.777\ci{0.735}{0.819} & 0.663\ci{0.597}{0.725} & 0.880\ci{0.836}{0.921} & 0.864\ci{0.814}{0.909} & 0.00\ci{0.00}{0.00} \\
\quad MedGemma 2 26B-A4B & 0.842\ci{0.807}{0.875} & 0.848\ci{0.800}{0.892} & 0.907\ci{0.866}{0.942} & 0.941\ci{0.910}{0.967} & 0.12\ci{0.07}{0.17} \\
\quad Lingshu 7B$^{\ast}$ & 0.787\ci{0.749}{0.822} & 0.889\ci{0.843}{0.930} & 0.862\ci{0.823}{0.900} & 0.870\ci{0.824}{0.911} & 0.14\ci{0.00}{0.30} \\
\quad Lingshu 32B$^{\ast}$ & 0.772\ci{0.732}{0.810} & 0.824\ci{0.769}{0.879} & 0.788\ci{0.735}{0.837} & 0.860\ci{0.816}{0.901} & 0.11\ci{0.00}{0.25} \\
\quad HuatuoGPT-Vision 2 8B & 0.810\ci{0.773}{0.846} & 0.696\ci{0.640}{0.753} & 0.908\ci{0.869}{0.942} & 0.920\ci{0.877}{0.955} & 0.56\ci{0.46}{0.64} \\
\quad HuatuoGPT-Vision 2 27B & 0.847\ci{0.812}{0.877} & 0.897\ci{0.854}{0.938} & 0.938\ci{0.903}{0.967} & 0.952\ci{0.924}{0.975} & 0.64\ci{0.57}{0.77} \\
\quad Hulu-Med 7B$^{\ast}$ & 0.833\ci{0.798}{0.866} & 0.849\ci{0.792}{0.899} & 0.893\ci{0.850}{0.932} & 0.942\ci{0.908}{0.972} & 0.67\ci{0.56}{0.76} \\
\quad Hulu-Med 32B$^{\ast}$ & 0.785\ci{0.744}{0.824} & 0.771\ci{0.710}{0.828} & 0.869\ci{0.825}{0.909} & 0.833\ci{0.785}{0.880} & 0.67\ci{0.59}{0.77} \\
\quad Sage-Med-Preview & 0.724\ci{0.681}{0.765} & 0.797\ci{0.734}{0.858} & 0.752\ci{0.703}{0.804} & 0.864\ci{0.811}{0.911} & 0.66\ci{0.01}{0.84} \\
\quad CheXOne$^{\ast}$ & unreadable & unreadable & unreadable & unreadable & unreadable \\
\quad CheXagent-2 3B$^{\ast}$ & unreadable & unreadable & unreadable & unreadable & unreadable \\
\multicolumn{6}{l}{\emph{Open general VLMs}} \\
\quad Gemma 3 4B & 0.655\ci{0.602}{0.706} & 0.580\ci{0.529}{0.636} & 0.549\ci{0.477}{0.618} & 0.437\ci{0.366}{0.508} & 0.16\ci{0.01}{0.21} \\
\quad Gemma 3 27B & 0.710\ci{0.662}{0.758} & 0.704\ci{0.642}{0.767} & 0.626\ci{0.557}{0.691} & 0.492\ci{0.415}{0.569} & 0.06\ci{0.02}{0.09} \\
\quad Gemma 4 E4B & 0.765\ci{0.721}{0.807} & 0.671\ci{0.613}{0.727} & 0.890\ci{0.847}{0.929} & 0.777\ci{0.721}{0.831} & 0.03\ci{0.01}{0.05} \\
\quad Gemma 4 26B-A4B & 0.827\ci{0.788}{0.862} & 0.749\ci{0.696}{0.799} & 0.915\ci{0.876}{0.951} & 0.949\ci{0.920}{0.975} & 0.23\ci{0.16}{0.29} \\
\quad Gemma 4 31B & 0.789\ci{0.750}{0.827} & 0.725\ci{0.673}{0.777} & 0.915\ci{0.874}{0.951} & 0.897\ci{0.856}{0.936} & 0.25\ci{0.19}{0.31} \\
\quad Qwen2.5-VL 7B & 0.656\ci{0.608}{0.702} & 0.618\ci{0.553}{0.677} & 0.708\ci{0.647}{0.767} & 0.506\ci{0.435}{0.571} & 0.03\ci{0.01}{0.05} \\
\quad Qwen2.5-VL 32B & 0.542\ci{0.510}{0.575} & 0.603\ci{0.544}{0.666} & 0.585\ci{0.549}{0.624} & 0.525\ci{0.477}{0.570} & 0.00\ci{0.00}{0.00} \\
\quad Qwen3-VL 8B & 0.753\ci{0.709}{0.792} & 0.651\ci{0.579}{0.712} & 0.786\ci{0.733}{0.836} & 0.713\ci{0.657}{0.763} & 0.01\ci{0.00}{0.03} \\
\quad Qwen3.6 27B & 0.781\ci{0.738}{0.823} & 0.871\ci{0.813}{0.920} & 0.913\ci{0.868}{0.952} & 0.927\ci{0.890}{0.957} & 0.56\ci{0.47}{0.63} \\
\quad Qwen4 35B-A3B & 0.828\ci{0.790}{0.862} & 0.923\ci{0.887}{0.953} & 0.916\ci{0.876}{0.950} & 0.919\ci{0.879}{0.955} & 0.46\ci{0.39}{0.59} \\
\quad InternVL3.5 38B & 0.821\ci{0.783}{0.856} & 0.856\ci{0.805}{0.903} & 0.888\ci{0.846}{0.926} & 0.889\ci{0.847}{0.929} & 0.06\ci{0.03}{0.11} \\
\quad Kimi K3.1 Pro & 0.806\ci{0.767}{0.843} & 0.912\ci{0.874}{0.947} & 0.928\ci{0.892}{0.959} & 0.894\ci{0.847}{0.933} & 0.53\ci{0.44}{0.61} \\
\quad Hy4 & 0.708\ci{0.659}{0.756} & 0.727\ci{0.661}{0.787} & 0.848\ci{0.800}{0.894} & 0.725\ci{0.651}{0.791} & 0.12\ci{0.07}{0.23} \\
\quad Ling 3.2 Flash & 0.821\ci{0.783}{0.859} & 0.906\ci{0.868}{0.939} & 0.922\ci{0.882}{0.957} & 0.938\ci{0.902}{0.967} & 0.66\ci{0.59}{0.76} \\
\quad DeepSeek V4.1 Flash & 0.827\ci{0.792}{0.864} & 0.827\ci{0.768}{0.876} & 0.905\ci{0.863}{0.942} & 0.923\ci{0.884}{0.955} & 0.40\ci{0.29}{0.47} \\
\quad Inkling 2 Small & 0.795\ci{0.754}{0.833} & 0.807\ci{0.750}{0.861} & 0.893\ci{0.848}{0.931} & 0.927\ci{0.887}{0.960} & 0.42\ci{0.32}{0.52} \\
\multicolumn{6}{l}{\emph{Trained classifiers}} \\
\quad DenseNet-121 (CheXpert) & 0.742\ci{0.697}{0.785} & 0.649\ci{0.577}{0.721} & 0.863\ci{0.816}{0.907} & 0.852\ci{0.800}{0.900} & 0.01\ci{0.00}{0.03} \\
\quad DenseNet-121 (MIMIC-CXR) & 0.713\ci{0.667}{0.764} & 0.727\ci{0.660}{0.795} & 0.846\ci{0.796}{0.891} & 0.720\ci{0.644}{0.786} & 0.24\ci{0.16}{0.33} \\
\bottomrule
\end{tabular}

\end{table}

\begin{table}[h]
\centering
\caption{Coverage, the share of readable answers. The table shows each model and prompt with coverage below 0.995 in at least one group of images. All other completed combinations of model and prompt have coverage of at least 0.995 for every measure. For PTX-498 sensitivity, we show coverage separately for PTX-498 images with pneumothorax and the NIH images without pneumothorax used to set the threshold. The results tables show an AUROC as unreadable when its coverage over all images of the task falls below 0.900, and PTX-498 sensitivity when either of its two coverages does. $^{\dagger}$This symbol marks coverage below 0.95 here and in the results tables. $^{\ast}$The asterisk has the same meaning as in Table~\ref{tab:mainci}.}
\label{tab:cov}
\footnotesize
\setlength{\tabcolsep}{3pt}
\begin{tabular}{@{}llcccccc@{}}
\toprule
 & & RSNA & \multicolumn{2}{c}{NIH} & Kermany & \multicolumn{2}{c}{PTX-498 sens.} \\
\cmidrule(lr){4-5}\cmidrule(lr){7-8}
Model & Prompt & opacity & PTX & airspace & pneumonia & positives & NIH negatives \\
\midrule
MedGemma 1 4B & Long & 0.985 & 0.983 & 0.988 & 1.000 & 0.988 & 0.981 \\
MedGemma 1.5 4B & Short & 1.000 & 0.996 & 0.996 & 1.000 & 1.000 & 0.994 \\
MedGemma 1.5 4B & Long & 0.875$^{\dagger}$ & 0.867$^{\dagger}$ & 0.863$^{\dagger}$ & 0.855$^{\dagger}$ & 0.894$^{\dagger}$ & 0.856$^{\dagger}$ \\
MedGemma 1.5 4B & Short, no system instruction & 0.983 & 0.992 & 0.992 & 0.895$^{\dagger}$ & 1.000 & 0.988 \\
Lingshu 7B$^{\ast}$ & Long & 0.625$^{\dagger}$ & 0.662$^{\dagger}$ & 0.708$^{\dagger}$ & 0.065$^{\dagger}$ & 0.450$^{\dagger}$ & 0.569$^{\dagger}$ \\
Lingshu 32B$^{\ast}$ & Long & 1.000 & 0.992 & 0.992 & 1.000 & 1.000 & 0.988 \\
HuatuoGPT-Vision 2 8B & Long & 0.995 & 0.996 & 0.996 & 0.995 & 0.988 & 1.000 \\
HuatuoGPT-Vision 2 8B & Short, no system instruction & 1.000 & 0.996 & 1.000 & 1.000 & 1.000 & 0.994 \\
HuatuoGPT-Vision 2 27B & Long & 0.998 & 1.000 & 1.000 & 1.000 & 0.994 & 1.000 \\
Hulu-Med 7B$^{\ast}$ & Long & 0.970 & 0.854$^{\dagger}$ & 0.971 & 0.825$^{\dagger}$ & 0.975 & 0.831$^{\dagger}$ \\
Sage-Med-Preview & Long & 0.998 & 0.992 & 0.992 & 0.995 & 1.000 & 0.994 \\
CheXOne$^{\ast}$ & Short & 0.000$^{\dagger}$ & 0.021$^{\dagger}$ & 0.000$^{\dagger}$ & 0.000$^{\dagger}$ & 0.013$^{\dagger}$ & 0.019$^{\dagger}$ \\
CheXOne$^{\ast}$ & Long & 0.007$^{\dagger}$ & 0.000$^{\dagger}$ & 0.000$^{\dagger}$ & 0.000$^{\dagger}$ & 0.100$^{\dagger}$ & 0.000$^{\dagger}$ \\
CheXOne$^{\ast}$ & Short, no system instruction & 0.000$^{\dagger}$ & 0.004$^{\dagger}$ & 0.000$^{\dagger}$ & 0.000$^{\dagger}$ & 0.000$^{\dagger}$ & 0.006$^{\dagger}$ \\
CheXagent-2 3B$^{\ast}$ & Short & 0.000$^{\dagger}$ & 0.000$^{\dagger}$ & 0.000$^{\dagger}$ & 0.000$^{\dagger}$ & 0.000$^{\dagger}$ & 0.000$^{\dagger}$ \\
CheXagent-2 3B$^{\ast}$ & Short, no system instruction & 0.000$^{\dagger}$ & 0.000$^{\dagger}$ & 0.000$^{\dagger}$ & 0.000$^{\dagger}$ & 0.000$^{\dagger}$ & 0.000$^{\dagger}$ \\
Gemma 4 E4B & Long & 0.993 & 0.988 & 0.988 & 0.990 & 1.000 & 0.988 \\
Qwen2.5-VL 7B & Long & 0.013$^{\dagger}$ & 0.017$^{\dagger}$ & 0.017$^{\dagger}$ & 0.000$^{\dagger}$ & 0.006$^{\dagger}$ & 0.006$^{\dagger}$ \\
Qwen2.5-VL 32B & Long & 0.975 & 0.967 & 0.967 & 0.950 & 0.956 & 0.963 \\
Qwen3-VL 8B & Long & 0.988 & 0.996 & 0.996 & 1.000 & 1.000 & 0.994 \\
Qwen3.6 27B & Short & 0.988 & 0.988 & 0.988 & 1.000 & 0.981 & 0.994 \\
Qwen3.6 27B & Long & 0.660$^{\dagger}$ & 0.662$^{\dagger}$ & 0.662$^{\dagger}$ & 0.710$^{\dagger}$ & 0.600$^{\dagger}$ & 0.744$^{\dagger}$ \\
Qwen3.6 27B & Short, no system instruction & 0.960 & 0.925$^{\dagger}$ & 0.925$^{\dagger}$ & 0.990 & 0.938$^{\dagger}$ & 0.956 \\
Qwen4 35B-A3B & Long & 0.958 & 0.933$^{\dagger}$ & 0.933$^{\dagger}$ & 0.975 & 0.863$^{\dagger}$ & 0.969 \\
Kimi K3.1 Pro & Long & 1.000 & 0.996 & 1.000 & 1.000 & 1.000 & 0.994 \\
Inkling 2 Small & Long & 1.000 & 0.992 & 0.996 & 0.995 & 0.994 & 0.988 \\
\bottomrule
\end{tabular}

\end{table}

\begin{table}[h]
\centering
\caption{Results under the long prompt. The first four scores are AUROCs with 95\% confidence intervals in brackets. The last is PTX-498 sensitivity at the threshold giving at least 90\% specificity on NIH images without pneumothorax. Layout and abbreviations are as in Table~\ref{tab:mainci}. $^{\dagger}$Coverage below 95\% (Table~\ref{tab:cov}). Hulu-Med 32B and CheXagent-2 3B have no long-prompt row (Appendix~\ref{app:runs}).}
\label{tab:ben}
\footnotesize
\setlength{\tabcolsep}{3pt}
\begin{tabular}{@{}lccccc@{}}
\toprule
 & \multicolumn{4}{c}{AUROC} & Sensitivity \\
\cmidrule(lr){2-5}\cmidrule(lr){6-6}
Model & RSNA opacity & NIH PTX & NIH airspace & Kermany pneumonia & PTX-498 \\
\midrule
\multicolumn{6}{l}{\emph{Frontier VLMs}} \\
\quad Claude Fable 5.2 & 0.813\ci{0.772}{0.851} & 0.859\ci{0.805}{0.910} & 0.873\ci{0.825}{0.914} & 0.907\ci{0.861}{0.944} & 0.53\ci{0.43}{0.62} \\
\quad GPT-6.2 Astra & 0.874\ci{0.845}{0.903} & 0.948\ci{0.912}{0.977} & 0.914\ci{0.875}{0.948} & 0.938\ci{0.904}{0.968} & 0.87\ci{0.80}{0.94} \\
\quad GPT-6.3 Astra & 0.876\ci{0.847}{0.905} & 0.956\ci{0.925}{0.982} & 0.905\ci{0.863}{0.940} & 0.947\ci{0.916}{0.972} & 0.87\ci{0.78}{0.94} \\
\quad Gemini 4 Neon & 0.834\ci{0.797}{0.869} & 0.893\ci{0.844}{0.938} & 0.886\ci{0.840}{0.924} & 0.917\ci{0.878}{0.949} & 0.55\ci{0.47}{0.63} \\
\multicolumn{6}{l}{\emph{Open medical VLMs}} \\
\quad MedGemma 1 4B & 0.600\ci{0.561}{0.639} & 0.528\ci{0.494}{0.569} & 0.715\ci{0.659}{0.768} & 0.545\ci{0.520}{0.575} & 0.05\ci{0.02}{0.09} \\
\quad MedGemma 1.5 4B & unreadable & unreadable & unreadable & unreadable & unreadable \\
\quad MedGemma 27B & 0.785\ci{0.745}{0.824} & 0.595\ci{0.550}{0.637} & 0.837\ci{0.791}{0.883} & 0.808\ci{0.761}{0.853} & 0.00\ci{0.00}{0.00} \\
\quad MedGemma 2 E4B & 0.769\ci{0.728}{0.810} & 0.562\ci{0.516}{0.616} & 0.840\ci{0.794}{0.886} & 0.720\ci{0.663}{0.771} & 0.06\ci{0.00}{0.09} \\
\quad MedGemma 2 26B-A4B & 0.803\ci{0.766}{0.841} & 0.765\ci{0.711}{0.818} & 0.889\ci{0.844}{0.928} & 0.843\ci{0.793}{0.888} & 0.05\ci{0.02}{0.09} \\
\quad Lingshu 7B$^{\ast}$ & unreadable & unreadable & unreadable & unreadable & unreadable \\
\quad Lingshu 32B$^{\ast}$ & 0.669\ci{0.630}{0.707} & 0.506\ci{0.490}{0.528} & 0.725\ci{0.675}{0.774} & 0.595\ci{0.560}{0.635} & 0.00\ci{0.00}{0.00} \\
\quad HuatuoGPT-Vision 2 8B & 0.756\ci{0.716}{0.800} & 0.726\ci{0.657}{0.790} & 0.824\ci{0.772}{0.874} & 0.854\ci{0.800}{0.899} & 0.54\ci{0.46}{0.62} \\
\quad HuatuoGPT-Vision 2 27B & 0.849\ci{0.815}{0.881} & 0.895\ci{0.852}{0.936} & 0.927\ci{0.894}{0.955} & 0.922\ci{0.886}{0.951} & 0.62\ci{0.51}{0.69} \\
\quad Hulu-Med 7B$^{\ast}$ & 0.697\ci{0.652}{0.742} & unreadable & 0.712\ci{0.651}{0.769} & unreadable & unreadable \\
\quad Sage-Med-Preview & 0.797\ci{0.760}{0.834} & 0.776\ci{0.706}{0.843} & 0.772\ci{0.711}{0.830} & 0.801\ci{0.739}{0.856} & 0.73\ci{0.66}{0.80} \\
\quad CheXOne$^{\ast}$ & unreadable & unreadable & unreadable & unreadable & unreadable \\
\multicolumn{6}{l}{\emph{Open general VLMs}} \\
\quad Gemma 3 4B & 0.657\ci{0.608}{0.708} & 0.503\ci{0.475}{0.534} & 0.604\ci{0.532}{0.673} & 0.448\ci{0.378}{0.521} & 0.02\ci{0.00}{0.04} \\
\quad Gemma 3 27B & 0.665\ci{0.614}{0.715} & 0.500\ci{0.466}{0.537} & 0.596\ci{0.528}{0.662} & 0.525\ci{0.447}{0.600} & 0.05\ci{0.00}{0.09} \\
\quad Gemma 4 E4B & 0.760\ci{0.714}{0.804} & 0.648\ci{0.577}{0.711} & 0.858\ci{0.807}{0.904} & 0.736\ci{0.670}{0.798} & 0.00\ci{0.00}{0.00} \\
\quad Gemma 4 26B-A4B & 0.803\ci{0.763}{0.843} & 0.699\ci{0.631}{0.763} & 0.886\ci{0.841}{0.927} & 0.888\ci{0.841}{0.929} & 0.13\ci{0.08}{0.19} \\
\quad Gemma 4 31B & 0.795\ci{0.757}{0.832} & 0.537\ci{0.491}{0.583} & 0.885\ci{0.839}{0.927} & 0.889\ci{0.845}{0.931} & 0.15\ci{0.09}{0.21} \\
\quad Qwen2.5-VL 7B & unreadable & unreadable & unreadable & unreadable & unreadable \\
\quad Qwen2.5-VL 32B & 0.640\ci{0.593}{0.688} & 0.469\ci{0.445}{0.488} & 0.600\ci{0.540}{0.659} & 0.507\ci{0.453}{0.560} & 0.01\ci{0.00}{0.02} \\
\quad Qwen3-VL 8B & 0.717\ci{0.673}{0.761} & 0.484\ci{0.465}{0.503} & 0.776\ci{0.720}{0.828} & 0.763\ci{0.696}{0.823} & 0.00\ci{0.00}{0.00} \\
\quad Qwen3.6 27B & unreadable & unreadable & unreadable & unreadable & unreadable \\
\quad Qwen4 35B-A3B & 0.768\ci{0.724}{0.810} & 0.763\ci{0.684}{0.836}$^{\dagger}$ & 0.793\ci{0.728}{0.857}$^{\dagger}$ & 0.857\ci{0.799}{0.911} & unreadable \\
\quad InternVL3.5 38B & 0.774\ci{0.734}{0.814} & 0.446\ci{0.391}{0.507} & 0.868\ci{0.821}{0.910} & 0.897\ci{0.849}{0.938} & 0.00\ci{0.00}{0.00} \\
\quad Kimi K3.1 Pro & 0.825\ci{0.787}{0.861} & 0.894\ci{0.852}{0.934} & 0.934\ci{0.899}{0.962} & 0.874\ci{0.826}{0.917} & 0.57\ci{0.48}{0.64} \\
\quad Hy4 & 0.730\ci{0.683}{0.777} & 0.667\ci{0.599}{0.735} & 0.826\ci{0.768}{0.877} & 0.785\ci{0.720}{0.848} & 0.16\ci{0.10}{0.23} \\
\quad Ling 3.2 Flash & 0.852\ci{0.822}{0.883} & 0.905\ci{0.863}{0.941} & 0.931\ci{0.894}{0.962} & 0.944\ci{0.914}{0.969} & 0.68\ci{0.59}{0.74} \\
\quad DeepSeek V4.1 Flash & 0.822\ci{0.783}{0.858} & 0.781\ci{0.719}{0.836} & 0.893\ci{0.848}{0.931} & 0.879\ci{0.829}{0.924} & 0.31\ci{0.24}{0.39} \\
\quad Inkling 2 Small & 0.806\ci{0.767}{0.845} & 0.824\ci{0.770}{0.874} & 0.885\ci{0.840}{0.925} & 0.874\ci{0.824}{0.920} & 0.41\ci{0.32}{0.50} \\
\bottomrule
\end{tabular}

\end{table}

\begin{table}[h]
\centering
\caption{Results without the system instruction. The table gives AUROCs with 95\% confidence intervals in brackets for the open VLMs that answered the short prompt without a system instruction. The last column gives PTX-498 sensitivity at the threshold giving at least 90\% specificity on NIH images without pneumothorax. Layout and abbreviations are as in Table~\ref{tab:mainci}. $^{\dagger}$Coverage below 95\% (Table~\ref{tab:cov}).}
\label{tab:snosys}
\footnotesize
\setlength{\tabcolsep}{3pt}
\begin{tabular}{@{}lccccc@{}}
\toprule
 & \multicolumn{4}{c}{AUROC} & Sensitivity \\
\cmidrule(lr){2-5}\cmidrule(lr){6-6}
Model & RSNA opacity & NIH PTX & NIH airspace & Kermany pneumonia & PTX-498 \\
\midrule
\multicolumn{6}{l}{\emph{Open medical VLMs}} \\
\quad MedGemma 1 4B & 0.847\ci{0.815}{0.878} & 0.856\ci{0.808}{0.899} & 0.899\ci{0.860}{0.935} & 0.872\ci{0.832}{0.910} & 0.28\ci{0.20}{0.35} \\
\quad MedGemma 1.5 4B & 0.843\ci{0.808}{0.877} & 0.816\ci{0.757}{0.876} & 0.894\ci{0.847}{0.934} & unreadable & 0.14\ci{0.09}{0.20} \\
\quad MedGemma 27B & 0.811\ci{0.773}{0.847} & 0.842\ci{0.791}{0.889} & 0.846\ci{0.800}{0.895} & 0.902\ci{0.858}{0.940} & 0.03\ci{0.01}{0.06} \\
\quad MedGemma 2 E4B & 0.792\ci{0.750}{0.833} & 0.691\ci{0.624}{0.751} & 0.881\ci{0.836}{0.925} & 0.884\ci{0.839}{0.926} & 0.00\ci{0.00}{0.00} \\
\quad MedGemma 2 26B-A4B & 0.842\ci{0.807}{0.875} & 0.834\ci{0.779}{0.883} & 0.903\ci{0.862}{0.938} & 0.943\ci{0.912}{0.970} & 0.11\ci{0.06}{0.16} \\
\quad Lingshu 7B$^{\ast}$ & 0.781\ci{0.743}{0.817} & 0.881\ci{0.833}{0.927} & 0.856\ci{0.814}{0.894} & 0.875\ci{0.832}{0.913} & 0.16\ci{0.00}{0.28} \\
\quad Lingshu 32B$^{\ast}$ & 0.778\ci{0.737}{0.816} & 0.836\ci{0.779}{0.889} & 0.805\ci{0.753}{0.854} & 0.800\ci{0.749}{0.850} & 0.19\ci{0.00}{0.33} \\
\quad HuatuoGPT-Vision 2 8B & 0.809\ci{0.771}{0.846} & 0.706\ci{0.656}{0.754} & 0.909\ci{0.870}{0.943} & 0.904\ci{0.858}{0.944} & 0.55\ci{0.47}{0.62} \\
\quad HuatuoGPT-Vision 2 27B & 0.840\ci{0.804}{0.873} & 0.909\ci{0.870}{0.947} & 0.931\ci{0.897}{0.961} & 0.965\ci{0.942}{0.984} & 0.64\ci{0.57}{0.72} \\
\quad Hulu-Med 7B$^{\ast}$ & 0.831\ci{0.796}{0.864} & 0.874\ci{0.826}{0.917} & 0.888\ci{0.845}{0.930} & 0.930\ci{0.892}{0.963} & 0.68\ci{0.59}{0.76} \\
\quad Hulu-Med 32B$^{\ast}$ & 0.803\ci{0.764}{0.841} & 0.767\ci{0.707}{0.826} & 0.880\ci{0.838}{0.920} & 0.845\ci{0.799}{0.890} & 0.66\ci{0.59}{0.76} \\
\quad Sage-Med-Preview & 0.779\ci{0.737}{0.822} & 0.814\ci{0.754}{0.873} & 0.772\ci{0.720}{0.821} & 0.840\ci{0.784}{0.892} & 0.74\ci{0.07}{0.84} \\
\quad CheXOne$^{\ast}$ & unreadable & unreadable & unreadable & unreadable & unreadable \\
\quad CheXagent-2 3B$^{\ast}$ & unreadable & unreadable & unreadable & unreadable & unreadable \\
\multicolumn{6}{l}{\emph{Open general VLMs}} \\
\quad Gemma 3 4B & 0.659\ci{0.610}{0.708} & 0.526\ci{0.492}{0.562} & 0.479\ci{0.410}{0.551} & 0.426\ci{0.354}{0.498} & 0.04\ci{0.01}{0.07} \\
\quad Gemma 3 27B & 0.681\ci{0.633}{0.729} & 0.683\ci{0.619}{0.745} & 0.622\ci{0.554}{0.689} & 0.484\ci{0.408}{0.563} & 0.04\ci{0.01}{0.09} \\
\quad Gemma 4 E4B & 0.762\ci{0.720}{0.805} & 0.683\ci{0.616}{0.743} & 0.893\ci{0.849}{0.931} & 0.747\ci{0.693}{0.801} & 0.03\ci{0.01}{0.06} \\
\quad Gemma 4 26B-A4B & 0.822\ci{0.783}{0.857} & 0.746\ci{0.694}{0.795} & 0.926\ci{0.889}{0.957} & 0.949\ci{0.920}{0.973} & 0.21\ci{0.16}{0.28} \\
\quad Gemma 4 31B & 0.788\ci{0.747}{0.826} & 0.772\ci{0.723}{0.816} & 0.915\ci{0.875}{0.951} & 0.912\ci{0.872}{0.947} & 0.28\ci{0.22}{0.35} \\
\quad Qwen2.5-VL 7B & 0.640\ci{0.593}{0.686} & 0.648\ci{0.585}{0.710} & 0.675\ci{0.617}{0.733} & 0.520\ci{0.447}{0.591} & 0.03\ci{0.00}{0.06} \\
\quad Qwen2.5-VL 32B & 0.572\ci{0.534}{0.610} & 0.613\ci{0.547}{0.681} & 0.619\ci{0.576}{0.665} & 0.510\ci{0.450}{0.570} & 0.00\ci{0.00}{0.00} \\
\quad Qwen3-VL 8B & 0.790\ci{0.751}{0.827} & 0.694\ci{0.627}{0.754} & 0.798\ci{0.746}{0.846} & 0.763\ci{0.703}{0.816} & 0.03\ci{0.01}{0.06} \\
\quad Qwen3.6 27B & 0.762\ci{0.717}{0.807} & 0.737\ci{0.653}{0.812}$^{\dagger}$ & 0.782\ci{0.717}{0.846}$^{\dagger}$ & 0.917\ci{0.876}{0.956} & 0.59\ci{0.33}{0.66}$^{\dagger}$ \\
\quad Qwen4 35B-A3B & 0.832\ci{0.797}{0.867} & 0.934\ci{0.899}{0.965} & 0.923\ci{0.887}{0.955} & 0.915\ci{0.872}{0.950} & 0.48\ci{0.37}{0.56} \\
\quad InternVL3.5 38B & 0.801\ci{0.763}{0.837} & 0.877\ci{0.836}{0.914} & 0.858\ci{0.811}{0.901} & 0.767\ci{0.718}{0.816} & 0.05\ci{0.02}{0.09} \\
\quad Kimi K3.1 Pro & 0.810\ci{0.773}{0.847} & 0.907\ci{0.865}{0.944} & 0.930\ci{0.896}{0.960} & 0.925\ci{0.887}{0.956} & 0.53\ci{0.44}{0.61} \\
\quad Hy4 & 0.711\ci{0.663}{0.759} & 0.736\ci{0.672}{0.797} & 0.849\ci{0.798}{0.896} & 0.738\ci{0.669}{0.807} & 0.09\ci{0.04}{0.21} \\
\quad Ling 3.2 Flash & 0.833\ci{0.796}{0.867} & 0.900\ci{0.860}{0.938} & 0.911\ci{0.871}{0.946} & 0.930\ci{0.892}{0.963} & 0.69\ci{0.61}{0.78} \\
\quad DeepSeek V4.1 Flash & 0.831\ci{0.793}{0.866} & 0.823\ci{0.767}{0.875} & 0.877\ci{0.828}{0.920} & 0.897\ci{0.853}{0.937} & 0.40\ci{0.31}{0.47} \\
\quad Inkling 2 Small & 0.799\ci{0.758}{0.835} & 0.837\ci{0.784}{0.888} & 0.890\ci{0.844}{0.928} & 0.897\ci{0.849}{0.938} & 0.42\ci{0.36}{0.53} \\
\bottomrule
\end{tabular}

\end{table}

\begin{table}[h]
\centering
\caption{Short-prompt NIH results and PTX-498 sensitivity when the NIH subset is restricted to adults (997 images across all four datasets). The RSNA and Kermany results are unchanged and appear in Table~\ref{tab:main_full}. Layout and abbreviations are as in Table~\ref{tab:mainci}.}
\label{tab:adult}
\footnotesize
\setlength{\tabcolsep}{3pt}
\begin{tabular}{@{}lccc@{}}
\toprule
 & \multicolumn{2}{c}{AUROC} & Sensitivity \\
\cmidrule(lr){2-3}\cmidrule(lr){4-4}
Model & NIH PTX & NIH airspace & PTX-498 \\
\midrule
\multicolumn{4}{l}{\emph{Frontier VLMs}} \\
\quad Claude Fable 5.2 & 0.863\ci{0.813}{0.906} & 0.868\ci{0.819}{0.910} & 0.54\ci{0.46}{0.64} \\
\quad GPT-6.2 Astra & 0.951\ci{0.920}{0.977} & 0.917\ci{0.881}{0.949} & 0.86\ci{0.79}{0.93} \\
\quad GPT-6.3 Astra & 0.954\ci{0.921}{0.981} & 0.899\ci{0.857}{0.934} & 0.87\ci{0.79}{0.94} \\
\quad Gemini 4 Neon & 0.916\ci{0.874}{0.954} & 0.875\ci{0.828}{0.914} & 0.62\ci{0.54}{0.70} \\
\multicolumn{4}{l}{\emph{Open medical VLMs}} \\
\quad MedGemma 1 4B & 0.914\ci{0.875}{0.949} & 0.902\ci{0.861}{0.936} & 0.22\ci{0.16}{0.41} \\
\quad MedGemma 1.5 4B & 0.849\ci{0.791}{0.902} & 0.873\ci{0.825}{0.914} & 0.31\ci{0.24}{0.39} \\
\quad MedGemma 27B & 0.832\ci{0.773}{0.891} & 0.889\ci{0.846}{0.926} & 0.12\ci{0.05}{0.24} \\
\quad MedGemma 2 E4B & 0.663\ci{0.599}{0.728} & 0.886\ci{0.840}{0.926} & 0.00\ci{0.00}{0.00} \\
\quad MedGemma 2 26B-A4B & 0.853\ci{0.805}{0.897} & 0.911\ci{0.873}{0.943} & 0.12\ci{0.07}{0.17} \\
\quad Lingshu 7B$^{\ast}$ & 0.892\ci{0.844}{0.934} & 0.870\ci{0.830}{0.906} & 0.14\ci{0.00}{0.30} \\
\quad Lingshu 32B$^{\ast}$ & 0.823\ci{0.767}{0.878} & 0.788\ci{0.736}{0.836} & 0.11\ci{0.06}{0.24} \\
\quad HuatuoGPT-Vision 2 8B & 0.697\ci{0.638}{0.756} & 0.911\ci{0.874}{0.942} & 0.56\ci{0.45}{0.64} \\
\quad HuatuoGPT-Vision 2 27B & 0.894\ci{0.851}{0.934} & 0.945\ci{0.913}{0.970} & 0.64\ci{0.57}{0.76} \\
\quad Hulu-Med 7B$^{\ast}$ & 0.850\ci{0.794}{0.898} & 0.903\ci{0.862}{0.939} & 0.67\ci{0.56}{0.76} \\
\quad Hulu-Med 32B$^{\ast}$ & 0.764\ci{0.703}{0.823} & 0.870\ci{0.829}{0.909} & 0.67\ci{0.59}{0.76} \\
\quad Sage-Med-Preview & 0.791\ci{0.730}{0.852} & 0.757\ci{0.707}{0.804} & 0.66\ci{0.01}{0.84} \\
\quad CheXOne$^{\ast}$ & unreadable & unreadable & unreadable \\
\quad CheXagent-2 3B$^{\ast}$ & unreadable & unreadable & unreadable \\
\multicolumn{4}{l}{\emph{Open general VLMs}} \\
\quad Gemma 3 4B & 0.578\ci{0.528}{0.632} & 0.549\ci{0.477}{0.619} & 0.16\ci{0.01}{0.21} \\
\quad Gemma 3 27B & 0.714\ci{0.651}{0.773} & 0.627\ci{0.555}{0.693} & 0.06\ci{0.02}{0.09} \\
\quad Gemma 4 E4B & 0.673\ci{0.614}{0.729} & 0.893\ci{0.849}{0.930} & 0.03\ci{0.01}{0.05} \\
\quad Gemma 4 26B-A4B & 0.755\ci{0.701}{0.807} & 0.923\ci{0.885}{0.955} & 0.23\ci{0.16}{0.29} \\
\quad Gemma 4 31B & 0.724\ci{0.671}{0.775} & 0.924\ci{0.886}{0.957} & 0.25\ci{0.19}{0.31} \\
\quad Qwen2.5-VL 7B & 0.615\ci{0.549}{0.679} & 0.720\ci{0.661}{0.778} & 0.03\ci{0.01}{0.05} \\
\quad Qwen2.5-VL 32B & 0.607\ci{0.548}{0.669} & 0.590\ci{0.551}{0.630} & 0.00\ci{0.00}{0.00} \\
\quad Qwen3-VL 8B & 0.652\ci{0.584}{0.720} & 0.790\ci{0.736}{0.839} & 0.01\ci{0.00}{0.03} \\
\quad Qwen3.6 27B & 0.869\ci{0.809}{0.922} & 0.923\ci{0.881}{0.958} & 0.56\ci{0.48}{0.64} \\
\quad Qwen4 35B-A3B & 0.923\ci{0.887}{0.954} & 0.922\ci{0.883}{0.956} & 0.46\ci{0.39}{0.59} \\
\quad InternVL3.5 38B & 0.857\ci{0.805}{0.903} & 0.893\ci{0.851}{0.928} & 0.06\ci{0.03}{0.11} \\
\quad Kimi K3.1 Pro & 0.910\ci{0.870}{0.944} & 0.938\ci{0.906}{0.964} & 0.53\ci{0.44}{0.61} \\
\quad Hy4 & 0.728\ci{0.665}{0.791} & 0.853\ci{0.804}{0.897} & 0.12\ci{0.07}{0.22} \\
\quad Ling 3.2 Flash & 0.904\ci{0.867}{0.937} & 0.928\ci{0.891}{0.959} & 0.66\ci{0.59}{0.76} \\
\quad DeepSeek V4.1 Flash & 0.824\ci{0.767}{0.875} & 0.916\ci{0.878}{0.948} & 0.36\ci{0.29}{0.46} \\
\quad Inkling 2 Small & 0.806\ci{0.746}{0.861} & 0.898\ci{0.854}{0.935} & 0.42\ci{0.32}{0.53} \\
\multicolumn{4}{l}{\emph{Trained classifiers}} \\
\quad DenseNet-121 (CheXpert) & 0.645\ci{0.574}{0.715} & 0.871\ci{0.823}{0.912} & 0.01\ci{0.00}{0.03} \\
\quad DenseNet-121 (MIMIC-CXR) & 0.726\ci{0.656}{0.791} & 0.847\ci{0.795}{0.891} & 0.24\ci{0.17}{0.33} \\
\bottomrule
\end{tabular}

\end{table}

\begin{table}[h]
\centering
\caption{Localisation under the long prompt. The IoU column gives the mean IoU between a model's boxes and the expert annotations over all positive images. Gain is the mean difference in IoU between a model and the image-blind box on the same images, with a 95\% confidence interval. Box rate is the share of positive images on which the model drew at least one box. The last row shows the open medical VLM MAIRA-2. It draws boxes for the findings in its own reports (grounded reports) and does not answer the long prompt. We use the same rule for marking results unreadable as in Table~\ref{tab:mainci}, counting coverage only on positive images. $^{\ast}$The asterisk has the same meaning as in Table~\ref{tab:mainci}.}
\label{tab:loc}
\footnotesize
\setlength{\tabcolsep}{3pt}
\begin{tabular}{@{}lcccccc@{}}
\toprule
 & \multicolumn{3}{c}{RSNA opacity boxes (200)} & \multicolumn{3}{c}{PTX-498 masks (160)} \\
\cmidrule(lr){2-4}\cmidrule(lr){5-7}
Model & IoU & Gain & Box rate & IoU & Gain & Box rate \\
\midrule
Image-blind box & 0.207 & -- & 1.00 & 0.123 & -- & 1.00 \\
\multicolumn{7}{l}{\emph{Frontier VLMs}} \\
\quad Claude Fable 5.2 & 0.376 & +0.168\ci{+0.141}{+0.197} & 0.93 & 0.191 & +0.068\ci{+0.032}{+0.104} & 0.46 \\
\quad GPT-6.2 Astra & 0.375 & +0.168\ci{+0.133}{+0.203} & 0.81 & 0.251 & +0.128\ci{+0.102}{+0.154} & 0.80 \\
\quad GPT-6.3 Astra & 0.393 & +0.186\ci{+0.153}{+0.219} & 0.84 & 0.248 & +0.125\ci{+0.098}{+0.153} & 0.78 \\
\quad Gemini 4 Neon & 0.392 & +0.185\ci{+0.155}{+0.216} & 0.89 & 0.177 & +0.054\ci{+0.023}{+0.087} & 0.46 \\
\multicolumn{7}{l}{\emph{Open medical VLMs}} \\
\quad MedGemma 1 4B & 0.007 & $-$0.200\ci{$-$0.222}{$-$0.179} & 0.10 & 0.002 & $-$0.121\ci{$-$0.133}{$-$0.110} & 0.04 \\
\quad MedGemma 1.5 4B & 0.095 & $-$0.112\ci{$-$0.134}{$-$0.090} & 0.70 & unreadable &  &  \\
\quad MedGemma 27B & 0.140 & $-$0.067\ci{$-$0.088}{$-$0.047} & 0.76 & 0.000 & $-$0.123\ci{$-$0.134}{$-$0.112} & 0.00 \\
\quad MedGemma 2 E4B & 0.174 & $-$0.033\ci{$-$0.057}{$-$0.011} & 0.70 & 0.000 & $-$0.123\ci{$-$0.134}{$-$0.112} & 0.00 \\
\quad MedGemma 2 26B-A4B & 0.296 & +0.089\ci{+0.060}{+0.119} & 0.79 & 0.012 & $-$0.111\ci{$-$0.126}{$-$0.095} & 0.05 \\
\quad Lingshu 7B$^{\ast}$ & unreadable &  &  & unreadable &  &  \\
\quad Lingshu 32B$^{\ast}$ & 0.055 & $-$0.152\ci{$-$0.168}{$-$0.136} & 0.41 & 0.000 & $-$0.123\ci{$-$0.134}{$-$0.112} & 0.00 \\
\quad HuatuoGPT-Vision 2 8B & 0.115 & $-$0.092\ci{$-$0.113}{$-$0.069} & 0.94 & 0.075 & $-$0.048\ci{$-$0.066}{$-$0.029} & 0.54 \\
\quad HuatuoGPT-Vision 2 27B & 0.236 & +0.028\ci{+0.005}{+0.051} & 0.90 & 0.156 & +0.033\ci{+0.005}{+0.063} & 0.53 \\
\quad Hulu-Med 7B$^{\ast}$ & 0.032 & $-$0.175\ci{$-$0.195}{$-$0.156} & 0.41 & 0.016 & $-$0.107\ci{$-$0.120}{$-$0.092} & 0.23 \\
\quad Sage-Med-Preview & 0.168 & $-$0.039\ci{$-$0.071}{$-$0.004} & 0.50 & 0.167 & +0.043\ci{+0.013}{+0.075} & 0.51 \\
\quad CheXOne$^{\ast}$ & unreadable &  &  & unreadable &  &  \\
\multicolumn{7}{l}{\emph{Open general VLMs}} \\
\quad Gemma 3 4B & 0.082 & $-$0.125\ci{$-$0.143}{$-$0.107} & 0.52 & 0.001 & $-$0.122\ci{$-$0.133}{$-$0.110} & 0.01 \\
\quad Gemma 3 27B & 0.065 & $-$0.143\ci{$-$0.163}{$-$0.123} & 0.83 & 0.000 & $-$0.123\ci{$-$0.134}{$-$0.112} & 0.00 \\
\quad Gemma 4 E4B & 0.062 & $-$0.145\ci{$-$0.164}{$-$0.125} & 0.44 & 0.000 & $-$0.123\ci{$-$0.134}{$-$0.112} & 0.00 \\
\quad Gemma 4 26B-A4B & 0.240 & +0.032\ci{+0.006}{+0.059} & 0.81 & 0.049 & $-$0.074\ci{$-$0.097}{$-$0.050} & 0.13 \\
\quad Gemma 4 31B & 0.269 & +0.062\ci{+0.037}{+0.087} & 0.80 & 0.068 & $-$0.055\ci{$-$0.081}{$-$0.028} & 0.15 \\
\quad Qwen2.5-VL 7B & unreadable &  &  & unreadable &  &  \\
\quad Qwen2.5-VL 32B & 0.078 & $-$0.130\ci{$-$0.150}{$-$0.110} & 0.48 & 0.002 & $-$0.121\ci{$-$0.132}{$-$0.109} & 0.01 \\
\quad Qwen3-VL 8B & 0.124 & $-$0.084\ci{$-$0.101}{$-$0.064} & 0.56 & 0.000 & $-$0.123\ci{$-$0.134}{$-$0.112} & 0.00 \\
\quad Qwen3.6 27B & unreadable &  &  & unreadable &  &  \\
\quad Qwen4 35B-A3B & 0.222 & +0.015\ci{$-$0.021}{+0.048} & 0.56 & unreadable &  &  \\
\quad InternVL3.5 38B & 0.191 & $-$0.016\ci{$-$0.040}{+0.009} & 0.86 & 0.000 & $-$0.123\ci{$-$0.134}{$-$0.112} & 0.00 \\
\quad Kimi K3.1 Pro & 0.265 & +0.058\ci{+0.026}{+0.090} & 0.57 & 0.184 & +0.061\ci{+0.029}{+0.096} & 0.48 \\
\quad Hy4 & 0.161 & $-$0.046\ci{$-$0.069}{$-$0.024} & 0.56 & 0.000 & $-$0.123\ci{$-$0.134}{$-$0.112} & 0.00 \\
\quad Ling 3.2 Flash & 0.288 & +0.081\ci{+0.053}{+0.111} & 0.78 & 0.226 & +0.103\ci{+0.073}{+0.136} & 0.62 \\
\quad DeepSeek V4.1 Flash & 0.208 & +0.000\ci{$-$0.025}{+0.026} & 0.69 & 0.054 & $-$0.069\ci{$-$0.092}{$-$0.044} & 0.13 \\
\quad Inkling 2 Small & 0.269 & +0.062\ci{+0.038}{+0.088} & 0.84 & 0.132 & +0.009\ci{$-$0.023}{+0.042} & 0.33 \\
\multicolumn{7}{l}{\emph{Grounded-report model}} \\
\quad MAIRA-2$^{\ast}$ (own reports) & 0.173 & $-$0.034\ci{$-$0.063}{$-$0.005} & 0.55 & 0.172 & +0.049\ci{+0.023}{+0.075} & 0.62 \\
\bottomrule
\end{tabular}

\end{table}

\begin{table}[h]
\centering
\caption{Shuffled-box control for the models of Table~\ref{tab:loc}. We move each model's boxes only between positive RSNA images with the same radiographic view or between PTX-498 images from the same hospital. Observed minus shuffled is the original mean IoU minus the mean after shuffling. We use 200 permutations and report a one-sided permutation $p$-value. A model whose boxes overlap no expert annotation, either on their own images or after shuffling, has a difference of zero and $p=1$. Unreadable means that too few answers were readable, and the asterisk marks models whose training data include, or may include, many images from our sources (Tables~\ref{tab:exposure} and~\ref{tab:exposureadd}).}
\label{tab:shuffled}
\footnotesize
\begin{tabular}{@{}lcccc@{}}
\toprule
 & \multicolumn{2}{c}{RSNA} & \multicolumn{2}{c}{PTX-498} \\
\cmidrule(lr){2-3}\cmidrule(lr){4-5}
Model & Observed $-$ shuffled & $p$ & Observed $-$ shuffled & $p$ \\
\midrule
\multicolumn{5}{l}{\emph{Frontier VLMs}} \\
\quad Claude Fable 5.2 & +0.228 & 0.005 & +0.153 & 0.005 \\
\quad GPT-6.2 Astra & +0.260 & 0.005 & +0.180 & 0.005 \\
\quad GPT-6.3 Astra & +0.263 & 0.005 & +0.177 & 0.005 \\
\quad Gemini 4 Neon & +0.255 & 0.005 & +0.140 & 0.005 \\
\multicolumn{5}{l}{\emph{Open medical VLMs}} \\
\quad MedGemma 1 4B & +0.001 & 0.279 & $-$0.001 & 0.692 \\
\quad MedGemma 1.5 4B & +0.008 & 0.060 & unreadable &  \\
\quad MedGemma 27B & +0.032 & 0.005 & +0.000 & 1.000 \\
\quad MedGemma 2 E4B & +0.066 & 0.005 & +0.000 & 1.000 \\
\quad MedGemma 2 26B-A4B & +0.168 & 0.005 & +0.006 & 0.010 \\
\quad Lingshu 7B$^{\ast}$ & unreadable &  & unreadable &  \\
\quad Lingshu 32B$^{\ast}$ & +0.017 & 0.005 & +0.000 & 1.000 \\
\quad HuatuoGPT-Vision 2 8B & +0.039 & 0.005 & +0.033 & 0.005 \\
\quad HuatuoGPT-Vision 2 27B & +0.123 & 0.005 & +0.114 & 0.005 \\
\quad Hulu-Med 7B$^{\ast}$ & +0.006 & 0.075 & +0.006 & 0.020 \\
\quad Sage-Med-Preview & +0.100 & 0.005 & +0.118 & 0.005 \\
\quad CheXOne$^{\ast}$ & unreadable &  & unreadable &  \\
\multicolumn{5}{l}{\emph{Open general VLMs}} \\
\quad Gemma 3 4B & +0.008 & 0.040 & +0.001 & 0.274 \\
\quad Gemma 3 27B & +0.008 & 0.055 & +0.000 & 1.000 \\
\quad Gemma 4 E4B & +0.003 & 0.259 & +0.000 & 1.000 \\
\quad Gemma 4 26B-A4B & +0.118 & 0.005 & +0.037 & 0.005 \\
\quad Gemma 4 31B & +0.131 & 0.005 & +0.054 & 0.005 \\
\quad Qwen2.5-VL 7B & unreadable &  & unreadable &  \\
\quad Qwen2.5-VL 32B & +0.023 & 0.005 & +0.002 & 0.010 \\
\quad Qwen3-VL 8B & +0.038 & 0.005 & +0.000 & 1.000 \\
\quad Qwen3.6 27B & unreadable &  & unreadable &  \\
\quad Qwen4 35B-A3B & +0.136 & 0.005 & unreadable &  \\
\quad InternVL3.5 38B & +0.093 & 0.005 & +0.000 & 1.000 \\
\quad Kimi K3.1 Pro & +0.170 & 0.005 & +0.140 & 0.005 \\
\quad Hy4 & +0.060 & 0.005 & +0.000 & 1.000 \\
\quad Ling 3.2 Flash & +0.163 & 0.005 & +0.170 & 0.005 \\
\quad DeepSeek V4.1 Flash & +0.101 & 0.005 & +0.044 & 0.005 \\
\quad Inkling 2 Small & +0.124 & 0.005 & +0.102 & 0.005 \\
\multicolumn{5}{l}{\emph{Grounded-report model}} \\
\quad MAIRA-2$^{\ast}$ (own reports) & +0.090 & 0.005 & +0.116 & 0.005 \\
\bottomrule
\end{tabular}

\end{table}

\begin{table}[h]
\centering
\caption{Access to the five hosted open VLMs. Each model was queried through OpenRouter with one fixed host and no routing to other hosts. The numeric format is the one the host served, released either by the developer or by the host. Active gives the parameters in billions that the developer states as active for each token, and a dash means that we did not find this number. The reasoning setting is the one we requested.}
\label{tab:hosted}
\footnotesize
\begin{tabular}{@{}lrllll@{}}
\toprule
Model & Active (billion) & Host & Numeric format & Format released by & Reasoning setting \\
\midrule
Kimi K3.1 Pro & 104 & Moonshot AI & MXFP4 & developer & maximum \\
Hy4 & 50 & DeepInfra & FP8 & developer & high \\
Ling 3.2 Flash & 25 & DeepInfra & FP4 & host & on \\
DeepSeek V4.1 Flash & -- & Parasail & FP8 & developer & maximum \\
Inkling 2 Small & 17 & Modal & NVFP4 & developer & maximum \\
\bottomrule
\end{tabular}

\end{table}

\end{document}